\documentclass[12pt,a4paper]{article}
\usepackage{amsmath}
\usepackage{amsthm}
\usepackage{amssymb}
\usepackage{graphicx}
\usepackage{subcaption}
\usepackage{enumerate}
\usepackage{enumitem}
\usepackage{comment}
\usepackage[numbers]{natbib}
\usepackage{url}
\usepackage{algorithm}
\usepackage{setspace}
\usepackage{mathdots}
\usepackage{textcomp}
\usepackage{blkarray, bigstrut}
\usepackage{mathtools}
\usepackage{xcolor}
\usepackage{booktabs}
\usepackage{array,longtable}
\usepackage{multirow}
\usepackage[normalem]{ulem}
\useunder{\uline}{\ul}{}
\usepackage{authblk}
\usepackage{etoolbox}
\usepackage{arydshln}
\usepackage{float}
\usepackage[colorlinks=true, allcolors=blue]{hyperref}

\usepackage{bm}

\usepackage{algpseudocode}

\usepackage{amsthm}
\newtheorem{theorem}{Theorem}
\newtheorem{corollary}{Corollary}
\newtheorem{lemma}{Lemma}

\newcommand{\rdaMetric}[2]{%
  \begin{tabular}[c]{@{}c@{}}
    #1\\[-1pt]
    {\scriptsize (#2)}
  \end{tabular}%
}

\newcommand{\rdaMetricbf}[2]{%
  \begin{tabular}[c]{@{}c@{}}
    \textbf{#1}\\[-1pt]
    {\scriptsize (#2)}
  \end{tabular}%
}

\expandafter\def\expandafter\normalsize\expandafter{%
    \normalsize%
    \setlength\abovedisplayskip{0pt}%
    \setlength\belowdisplayskip{4pt}%
    \setlength\abovedisplayshortskip{-8pt}%
    \setlength\belowdisplayshortskip{2pt}%
}

\theoremstyle{definition}
 \newtheorem{Ex}{Example}
\theoremstyle{definition}

\newcommand{\iid}{\overset{iid}{\sim}}
\newcommand{\ind}{\overset{ind}{\sim}}

\newcommand{\Capprox}{\overset{c}{\sim}}

\DeclareMathOperator*{\argmax}{\arg\max}   %

\newtheorem{exa}[Ex]{Example}

\newcommand{\bbR}{\mathbb{R}}
\newcommand{\bbE}{\mathbb{E}}
\newcommand{\bbP}{\mathbb{P}}
\newcommand{\cD}{\mathcal{D}}
\newcommand{\cS}{\mathcal{S}}
\newcommand{\cR}{\mathcal{R}}
\newcommand{\cT}{\mathcal{T}}

\newcommand{\cA}{\mathcal{A}}
\newcommand{\cB}{\mathcal{B}}

\newcommand{\Xtil}{\widetilde{\bm X}}

\newcommand{\be}{\bm\beta}
\newcommand{\bt}{\bm b}

\newcommand{\bu}{\bm u}
\newcommand{\bx}{\bm x}

\newcommand{\by}{\bm y}

\newcommand{\bP}{\bm P}

\newcommand{\neff}{n^{\mathrm{eff}}}

\newcommand{\diag}{\operatorname{diag}}

\DeclareMathOperator{\sign}{sign}

\def\spacingset#1{\renewcommand{\baselinestretch}%
{#1}\small\normalsize} \spacingset{1}

\title{
Robust Transfer Learning in Likelihood Agnostic Bayesian Regression Models
} 
\author{Jiakun Li*}
\author{Steffen Ventz} 
\affil{Division of Biostatistics \& Health Data Science, University of Minnesota Twin Cities, Minneapolis, MN 55414, USA.}

\begin{document}

\date{} %
  \maketitle

\begin{center}  
    {%
    \noindent
    $^*$ Correspondence to \texttt{li003453@umn.edu}
    }
\end{center}

\bigskip
\begin{abstract}

Transfer learning (TL) is a popular technique for leveraging information from auxiliary source studies to improve inference in a target population. However, gains in estimation accuracy do not necessarily translate to improved uncertainty quantification. Moreover, existing high-dimensional TL regression methods typically require separate computational procedures for different outcome models. We propose Spike-and-Slab Transfer Learning (SSTL), a likelihood-agnostic Bayesian TL framework for high-dimensional regression. Using a latent Gaussian representation, we construct flexible discrete spike-and-slab priors and develop a general-purpose Monte Carlo algorithm for posterior inference that converges exponentially fast for a broad range of outcome distributions. 
Theoretically, we show that under potentially censored outcomes, SSTL achieves faster contraction rates and detects smaller signals than single-study methods when there is at least one informative source study. 
Furthermore, we establish a Bernstein-von Mises theorem for SSTL that quantifies first-order rate efficiency gains for uncertainty quantification.
SSTL consistently outperforms existing approaches across two cancer application studies and multiple simulations covering linear, generalized linear, survival, quantile, and robust regression.
An R package implementing SSTL is available at \href{https://github.com/andyljk/SSTL}{https://github.com/andyljk/SSTL}.
\end{abstract}

\noindent%
\vfill

\spacingset{1.79} %
\section{Introduction}\label{sec: intro}

Many modern biomedical data science problems involve massive datasets, consisting of high-dimensional measurements collected on a small set of observations.
With such small sample sizes, models fit to a single study are typically unstable, producing unreliable predictions and variable selection. This can lead to poor scientific decision-making, especially in rare disease studies.
Recent efforts in reproducibility
have led to the creation of several open-source data platforms \citep{ross2016open}, such as TCGA \citep{weinstein2013cancer} and curatedOvarianData \citep{ganzfried2013}. These resources have enabled researchers to access supplemental source datasets from populations that are related, though not necessarily identical, to the target population. 

Transfer learning (TL) has recently emerged as a powerful tool that utilizes source data to directly optimize inference in the target population. 
Statistical TL methods frequently use variations of a two-step model \citep{li2022transfer, tian2023transfer} that obtain a pooled estimate and de-bias it towards the target population. While this strategy has led to substantial advances in high-dimensional regression, its applicability remains restricted to a narrow class of outcome distributions and its inference procedure lacks precise uncertainty quantification. Moreover, TL methods developed for different outcome types or estimands typically require separate computational procedures. For applications involving censoring, heavy-tailed error distributions, or other departures from standard outcome models, a unified TL approach would enable the selection of flexible statistical outcome models based on scientific grounds without the need of redesigning the TL procedure.

Uncertainty quantification in TL models presents a distinct challenge, since improvements in estimation accuracy do not necessarily translate to narrower confidence intervals with valid coverage. For example, confidence intervals constructed from debiased TL estimators \citep{tian2023transfer, li2023estimation} retain the single-study order \(n_{target}^{-1/2}\), even when informative source data are available. An important question is therefore whether information borrowed from source studies can improve the precision of inference as well as estimation accuracy. Bayesian inference offers a natural framework to address this question, as estimation, variable selection, and uncertainty quantification can all be based on a fully characterized posterior distribution. Although recent Bayesian TL methods \citep{lai2026trader, BLAST, CONCERT} have made substantial progress in high-dimensional linear regression, frequentist coverage and asymptotic efficiency of credible intervals remain insufficiently understood. Furthermore, the computational strategies underlying these methods cannot be easily extended to more general outcome distributions.

We propose spike-and-slab transfer learning (SSTL), a likelihood-agnostic Bayesian TL framework for robust integration of heterogeneous source data. SSTL anchors on the target study using a discrete spike-and-slab (DSS) prior on the target regression coefficients. Conditional DSS priors are then specified for source- and covariate-specific bias parameters, so that each source model is allowed to deviate partially or fully from the target outcome model. This design allows information transfer to be determined individually for each predictor in each source study, and provides full posterior uncertainty quantification for both estimation and variable selection.

Posterior inference for existing DSS models relies on Gaussian conjugacy or model-specific likelihood augmentation, which does not easily scale to high-dimensional TL models \citep{george1997approaches,albert1993bayesian, biswas2022scalable}. Motivated by this limitation, we introduce a latent Gaussian representation of SSTL inspired by the neuronized priors \citep{Neuro_Prior}, which enables scalable full posterior inference for non-Gaussian outcome models. This representation yields several novel DSS priors with desirable near-zero and tail properties for SSTL, including a new family of computationally efficient non-local slab distributions \cite{johnson2010use} that empirically perform best in prediction and variable selection. We construct a general-purpose, tuning-free MCMC algorithm based on slice sampling and show it converges exponentially fast to the posterior for a broad range of outcome models.

We establish optimal posterior contraction rates for the proposed prior distributions in the high-dimensional linear setting. In addition, we characterize the gains from TL in regression models with potentially censored outcomes, including accelerated failure time models. We show that SSTL attains faster posterior contraction rates, and can detect smaller signals than single-study methods when at least one source dataset is informative. To the best of our knowledge, these are the first theoretical results for high-dimensional Bayesian TL with censored outcomes. When no sources are informative, SSTL recovers the classical single-study contraction rate. We further establish a Bernstein–von Mises theorem characterizing the asymptotic efficiency of posterior uncertainty quantification. 
In particular, marginal credible intervals for nonzero target coefficients asymptotically attain nominal frequentist coverage and have length of order $(\neff_j)^{-1/2}$, where $\neff_j$ is the pooled sample size of the target study and all informative studies for the $j$th coefficient. To address source-to-target heterogeneity in practice, we develop a data-driven empirical Bayes algorithm to adaptively calibrate the strength of information transfer from each source study. Through several simulations and two real data applications, we show that SSTL consistently outperforms alternative TL methods.

The rest of the paper is organized as follows. Section \ref{sec: Methods} introduces our setup and the SSTL model. We provide theoretical results for our SSTL model in high-dimensional settings in Section \ref{sec: Theory}. Sections \ref{sec: Source selection} and \ref{sec: Posterior Inference} describe adaptive source selection and posterior computation, respectively. Simulation studies and two real-data applications are provided in Sections \ref{sec: Simulations} and \ref{sec: Real Data}. We conclude the paper with a discussion in Section \ref{sec: Discussion}.

\section{Methodology} \label{sec: Methods}

\textbf{Notation}. Throughout the manuscript, matrices, vectors, and scalars are denoted respectively with bold capitalized letters ($\bm X$), bold lowercase letters ($\bm x$), and lowercase letters ($x$). 
We use $\bm X^\prime$ to indicate the transpose of $\bm X$, and $\mathcal I(\cdot)$ denotes the indicator function. Sets are denoted by calligraphic letters such as $\cA$. For two real-valued functions $g$ and $h$, we use $g(t) \Capprox h(t)$ as $t \rightarrow t_0$ to indicate that $ \underset{t \rightarrow t_0}{\lim} g(t)/h(t) = C >0$ for some constant $C>0$.
We write $a_n\lesssim b_n$ if $a_n\le Cb_n$ for some constant $C>0$, $a_n \asymp b_n$ if $a_n$ and $b_n$ are of the same order, and $X_n \asymp_P Y_n$ if $X_n$ and $Y_n$ are of the same order in probability. We denote $\otimes$ as the product measure and $\|\cdot\|_{\rm TV}$ as the total variation distance.

\subsection{Settings}

The available data consists of  $K+1$ random samples $\mathcal D^{(k)}=\left \{\bm y^{(k)}, \bm X^{(k)}, \bm c^{(k)}, \bm C^{(k)}, \right \}$ for $k=T, 1, \ldots, K$, each consisting of $n_k$ observations from the target $T$ and $K$ source populations. The matrix $\bm X^{(k)} = [\bm x^{(k)}_{1}, \dots, \bm x^{(k)}_{n_k}]' \in \mathbb R^{n_k \times p}$ indicates the covariates and $\by^{(k)} \in \bbR^{n_k}$ denotes the outcomes. We assume that the same set of covariates is measured in each dataset and allow for potential missing outcome data encoded by $c^{(k)}_i \in \{0,1\}$, where $c^{(k)}_i=1$ indicates an observed outcome and $c^{(k)}_i=0$ indicates that $y^{(k)}_i \in \mathcal C^{(k)}_i =(c^{(k)}_{L,i}, c^{(k)}_{U,i}) \subset \mathbb R$ which includes potential right ($c^{(k)}_{U,i}=+\infty$), left ($c^{(k)}_{L,i}=-\infty$), and interval censoring as special cases. 
In the following, 
$\be^{(k)}, \bm\eta^{(k)}$ denote the vectors of covariate effects and nuisance parameters, respectively.

We consider settings where the sample size of the target population is substantially smaller than the number of predictors $p$, and only a small subset $s<p$ of these covariates impacts the outcome. The aim is to identify a subset $\cS \subseteq \{1, 2, \ldots, p\}$ of the predictors $\bm x^{(T)}_{i}$ with non-zero effect on the outcome and perform inference on the magnitude of their effects. The size of the source datasets can be substantially larger than $n_T$, which motivates the use of these auxiliary data to enhance the accuracy of inference on the target parameter $\bm \beta^{(T)}$, while accounting for potential biases $\bm b^{(k)}
=\bm \beta^{(k)}-\be^{(T)}$. 

\subsection{Outcome model} \label{sec:outcome_model}
We consider a general class of conditional outcome distributions in the target and source populations of the form
\begin{equation}\label{outcome:distribution}
y_i^{(k)} \mid \bx_i^{(k)} \iid p_{\sigma^{(k)}}(\cdot \mid \mu_i^{(k)}), \quad \cT\big(p_{\sigma^{(k)}}(\cdot \mid \mu_i^{(k)})\big) = g^{-1}(\mu_i^{(k)})
\end{equation}
where $\mu_i^{(k)} = \alpha^{(k)} + \bm x_i^{(k)}{'} \be^{(k)}$ is the linear predictor, $\alpha^{(k)}$ is an intercept, and $\sigma^{(k)}$ is a dispersion parameter. Under this specification, the linear predictors relate to a target functional $\cT$ (e.g., mean or quantile) of the conditional outcome distribution through a monotone link function $g(\cdot)$. This representation covers a broad range of outcome models, including exponential families $p_{\sigma}(y \mid \mu) \propto \exp\{ [y\theta - a(\theta) ]/\sigma\}$ with natural parameter $\theta$ and cumulant generating function $a(\cdot)$, satisfying $\mu=g(a'(\theta))$ (e.g., Logit, Probit and Poisson regression, with $\cT$ specified as the mean) or location–scale families,
$
g(y^{(k)}_i) = \mu^{(k)}_i + \sigma^{(k)} \epsilon^{(k)}_i$ with $\epsilon^{(k)}_i \iid f_\epsilon$.
Examples of the latter include: 
\begin{itemize}
\item[(i)] Let $\cT$ be the mean, $g(t)=t, c^{(k)}=1$, and $f_\epsilon = t_{df}$-distribution, we specify a linear regression model with a robust residual distribution.  

\item[(ii)] Let $\cT$ be the $\tau$-quantile, $g(t)=t$ or $\log(t)$, and let $f_\epsilon(\epsilon) \propto \exp\{-\rho_\tau(\epsilon)\}$ indicate the asymmetric Laplace distribution, where $\rho_\tau(\epsilon)$ is the classical check-loss function, we specify a classic quantile regression model \citep{koenker1978regression}.    

\item[(iii)] For $y>0$ a time-to-event outcome,  let $g(t)=\log(t)$, $\cT$ be the median, and $f_\epsilon$ the logistic or normal distribution, we specify log-logistic or log-normal accelerated failure time models \citep{wei1992}. If we instead let $\mathcal T$ be the {$1-e^{-1}$ quantile}, and $f_\epsilon$ a standard extreme-value distribution, then we specify a Weibull proportional hazards model.  
\end{itemize}

\subsection{The TL prior model} \label{sec: TL prior}
SSTL specifies a joint prior distribution for the parameters of the target and source models. It encourages information transfer between source and target data through (i) a prior distribution for the target study parameters $\be^{(T)}, \bm\eta^{(T)}$ and (ii) a conditional prior distribution for the parameters of the source studies $\be^{(k)}, \bm\eta^{(k)}$ given $\be^{(T)}, \bm\eta^{(T)}$. 
We first outline the prior distribution for the target model.

Several prior distributions have been proposed for inference and variable selection in high-dimensional settings \citep{carvalho2010horseshoe}. 
The discrete spike-and-slab (DSS) prior is given by 
\begin{equation} \label{eq:gen_DSS}
    \begin{aligned}
        {\beta^{(T)}_j} | {A_j^{(T)}} &\ind (1-{A_j^{(T)}}) \times \delta_0({\beta^{(T)}_j}) + {A_j^{(T)}} \times \pi_A({\beta^{(T)}_j}), \\ 
        {A_j^{(T)}} &\iid \text{Bern}(\omega^{(T)}),
    \end{aligned}
\end{equation}
with point-mass at $0$ and continuous heavy-tailed slab distribution $\pi_A$ for the non-zero components. This prior allows for exact variable selection and has been shown to have desirable optimality properties \citep{castillo2012needles, castillo2015bayesian, gao2020general}. 
Inspired by the DSS and recent work on neuronized priors \citep{Neuro_Prior}, we use the following augmented representation for the prior,
\begin{align} \label{eq:gen_neuro}
        {\beta^{(T)}_j} = H_{\psi^{(T)}}({v_j^{(T)}}) \times W_{\tau^{(T)}}({e_j^{(T)}}), \quad 
    {v_j^{(T)}}, {e_j^{(T)}} \overset{iid}{\sim} N(0,1) \text{ for } j=1, \ldots, p,
\end{align} 
where the {\it activation function} $H_{{\psi^{(T)}}}: \mathbb R \to [0, +\infty)$ controls the sparsity of ${\bm \beta^{(T)}}$ and the {\it slab-function} $W_{{\tau^{(T)}}}:  \mathbb R \to  \mathbb R$ controls the tails of the prior for the non-zero components of ${\bm \beta^{(T)}}$. 

\textbf{Spike-component}. In the following, we focus on activation functions of the form $H_{{\psi^{(T)}}}(v) = \mathcal I(v > {\psi^{(T)}})$ and the \textit{Rectified Linear Unit} (ReLU) function $H_{{\psi^{(T)}}}(v) = \max\{0, v-{\psi^{(T)}}\}$.  Under these activation functions, ${\beta^{(T)}_j} = 0$ when ${v_j^{(T)}} \le {\psi^{(T)}}$, thereby recovering the discrete spike component of the DSS model.

\textbf{Slab-component}. To specify the slab-function $W_{\tau^{(T)}}(\cdot)$, we introduce three distinct formulations that induce different behaviors of the slab-distribution $\pi_A({\beta^{(T)}_j})$ at zero and in the tails. This includes a novel non-local prior distribution \citep{johnson2010use, johnson2012bayesian,rossell2018tractable}  which, unlike standard continuous shrinkage priors $\pi_A$, enforces a vanishing prior density $\pi_A({\beta^{(T)}_j}) \rightarrow 0$ as ${\beta^{(T)}_j} \rightarrow 0$ to improve the identification of zero and non-zero coordinates of ${\bm \beta^{(T)}}$. %
We provide a derivation for each of the three specifications:

\begin{exa}[DSS with exponential slab]\label{Exa1}
In this implementation, 
we specify in the augmented representation \eqref{eq:gen_neuro} the ReLU activation function in combination with a linear slab function.  
Specifically, for a fixed ${\tau^{(T)}} >0$, 
\begin{equation}\label{eq:linear:DSS}
\begin{aligned}
H_{{\psi^{(T)}}}(v) = \max\{0, v-{\psi^{(T)}} \} \text{ and } W_{\tau^{(T)}}(e) = {\tau^{(T)}} \cdot e
\end{aligned}
\end{equation}
As detailed in Supplemental Lemma \ref{S-Lemma-Lap:DSS}, the corresponding DSS prior distribution $\pi({\be^{(T)}})$ is then given by the hierarchical model \eqref{eq:gen_DSS}, with
\begin{align*}
\omega^{(T)} &= 1-\Phi({\psi^{(T)}}), \\
\pi_{A}({\beta^{(T)}_j}) 
&= \frac{1}{2 \pi {\tau^{(T)}} (1-\Phi({\psi^{(T)}}))} \int_{0}^{+\infty} u^{-1} \exp{(-\frac{(u+{\psi^{(T)}})^2}{2}-\frac{({\beta^{(T)}_j})^2}{2 {(\tau^{(T)})^2} u^2}}) du  \\
&=\frac{1}{ \pi {\tau^{(T)}} } K_0\left( \frac{|{\beta^{(T)}_j}|}{ {\tau^{(T)}}}  \right) \quad \text{ if } {\psi^{(T)}} =0.
\end{align*}
Here $K_\nu(z)=z^{\nu}/2  \int_0^\infty u^{-(\nu+1)} e^{-(u+z^2/u)/2} du$ indicates the modified Bessel function of the second kind. 
By employing the linear slab function, we recovered the neuronized DSS prior from Shin and Liu \citep{Neuro_Prior}. Using properties of Bessel functions (see Lemma \ref{S-Lemma-Lap:DSS}), one can show the slab distribution has a negative log pole at ${\beta^{(T)}_j}=0$ and exponential tails
\begin{align}\label{eq:tails:exp}
\pi_{A}({\beta^{(T)}_j}) \Capprox
\begin{cases}    
{ - \log\left( \frac{|{\beta^{(T)}_j}|}{2{\tau^{(T)}}} \right)}  & \text{ as } {\beta^{(T)}_j} \rightarrow 0, \\
\left( \frac{|{\beta^{(T)}_j}|}{2{\tau^{(T)}}} \right)^{-1/2}   \exp\{-\frac{|{\beta^{(T)}_j}|}  {{\tau^{(T)}}} -{\psi^{(T)}} \sqrt{\frac{|{\beta^{(T)}_j}|}  {{\tau^{(T)}}}} \} & \text{ as } |{\beta^{(T)}_j}| \rightarrow \infty.
\end{cases}
\end{align}
\end{exa}

\begin{exa}[DSS with polynomial slab] \label{Exa2}
The second prior distribution we consider has a heavier-tailed slab density to avoid strong shrinkage of large signals compared to the previous slab distribution. Specifically, we specify the ReLU activation in combination with the exponential slab function,
\begin{align}\label{Rep:DSS:Cauchy}
\begin{aligned}
&H_{{\psi^{(T)}}}(v) = \max\{0, v-{\psi^{(T)}} \} \text{ and } W_{\tau^{(T)}}(e) = {\tau^{(T)}} \cdot \text{sign}(e) \exp(e^2/m) \\
&\text{ for } {\tau^{(T)}} >0, m=2,3,\dots. 
\end{aligned}
\end{align}
The following lemma provides properties of the proposed DSS prior from this construction. 

\begin{lemma}\label{lemma: cauchy dist}
The prior distribution $\pi({\bm \beta^{(T)}})$ with activation and slab functions specified as \eqref{Rep:DSS:Cauchy} corresponds to the DSS distribution \eqref{eq:gen_DSS} with
\begin{align*}
\omega^{(T)} &= 1-\Phi({\psi^{(T)}}), \text{ and}\\
\pi_{A}({\beta^{(T)}_j}) &= \frac{\sqrt{m{(\tau^{(T)})^m}}} {4\pi(1-\Phi({\psi^{(T)}}))} 
\times 
\int_{{\tau^{(T)}}}^{\infty} \frac{\exp\{-(|{\beta^{(T)}_j}|/u+{\psi^{(T)}})^2/2 \} }{u^{m/2+2} \sqrt{\log(|u|/{\tau^{(T)}})}} du.
\end{align*}
The above slab distribution is finite at ${\beta^{(T)}_j}=0$ and has polynomial tails, 
\begin{align}
 \pi_{A}({\beta^{(T)}_j}) \Capprox
\begin{cases}
\frac{\exp(-{(\psi^{(T)})^2}/2)} {2\sqrt{2\pi}\,{\tau^{(T)}} (1- \Phi({\psi^{(T)}}))}\sqrt{\frac{m}{m+2}} & \text{ as } |{\beta^{(T)}_j}| \rightarrow 0 \\
|{\beta^{(T)}_j}/{\tau^{(T)}}|^{-(m+2)/2} \times \log(|{\beta^{(T)}_j}|/{\tau^{(T)}})^{-1/2} & \text{ as } |{\beta^{(T)}_j}| \rightarrow \infty.
\end{cases}
\end{align}
\end{lemma}
\end{exa}

\begin{exa}[DSS with non-local slab]\label{Exa3}
Non-local prior distributions have been demonstrated to exhibit superior variable selection performance and faster posterior contraction rates compared to traditional ``local'' shrinkage priors \citep{johnson2010use, johnson2012bayesian}. %
Posterior inference for non-local prior distributions is non-trivial outside the scope of normal outcome models \citep{ johnson2012bayesian,rossell2018tractable}. We introduce a non-local prior distribution via the latent variable representation \eqref{eq:gen_neuro} that enables straightforward posterior inference via our MCMC sampler introduced in Section \ref{sec: Posterior Inference}.
To construct a DSS prior distribution with non-local slab density $\pi_A$, we define the ``fractional-power'' transformation
\begin{equation} \label{eq: dss nlp}
\begin{aligned}
&H_{{\psi^{(T)}}}(v) = \mathcal I(v > {\psi^{(T)}}) \text{ and } W_{\tau^{(T)}}(e) = {\tau^{(T)}} \cdot \text{sign}(e) \left( \exp(m e^2) - 1 \right)^{1/(2m)}, 
\\
&\text{ for } m \geq 2, {\tau^{(T)}} > 0. %
\end{aligned}
\end{equation}
The next lemma provides tail and near-zero properties of the proposed non-local prior. 

\begin{lemma}\label{lemma: nlp dist}
The prior distribution $\pi({\bm \beta^{(T)}})$ with activation and slab functions specified as \eqref{eq: dss nlp} corresponds to the DSS distribution \eqref{eq:gen_DSS} with
\begin{align*}
    \omega^{(T)} &= 1-\Phi({\psi^{(T)}}) \text{ and} \\
    \pi_{A}({\beta^{(T)}_j}) &= \frac{|{\beta^{(T)}_j}/{\tau^{(T)}}|^{2m-1}\big\{ \log(({\beta^{(T)}_j}/{\tau^{(T)}})^{2m}+1)/m\big\}^{-1/2}}{\sqrt{2\pi {(\tau^{(T)})^2}} \big(({\beta^{(T)}_j}/{\tau^{(T)}})^{2m}+1\big)^{(2m+1)/2m}}
\end{align*}
Moreover, for fixed \(m\geq 2\) and \({\tau^{(T)}}>0\), consider the lower envelope
\[
f_L({\beta^{(T)}_j})
=
\left\{\begin{array}{@{}l@{\quad}l@{}}
c_L \times \big(|{\beta^{(T)}_j}|/{\tau^{(T)}} \big)^{m-1}
& \text{ if } 0<|{\beta^{(T)}_j}|\le {\tau^{(T)}},\\[10pt]
c_L \times \displaystyle 
\big( |{\beta^{(T)}_j}|/{\tau^{(T)}}\big)^{-2}
\big\{\log\big(2(|{\beta^{(T)}_j}|/{\tau^{(T)}})^{2m}\big)\big\}^{-1/2}
& \text{ if } |{\beta^{(T)}_j}| > {\tau^{(T)}},
\end{array}\right.
\]
where $c_L = \frac{\sqrt{m}}{\sqrt{2\pi}{\tau^{(T)}}\,2^{1+1/(2m)}}$.
Similarly, define the upper envelope 
\[
f_U({\beta^{(T)}_j})
=
\left\{\begin{array}{@{}l@{\quad}l@{}}
c_U \times \big(|{\beta^{(T)}_j}|/{\tau^{(T)}} \big)^{m-1} ,
& \text{ if } 0<|{\beta^{(T)}_j}|\le {\tau^{(T)}},\\[10pt]
c_U \times \displaystyle 
\big( |{\beta^{(T)}_j}|/{\tau^{(T)}}\big)^{-2}
\big\{\log\big(1+(|{\beta^{(T)}_j}|/{\tau^{(T)}})^{2m}\big)\big\}^{-1/2},
& \text{ if } |{\beta^{(T)}_j}| > {\tau^{(T)}} .
\end{array}\right.
\]
where $c_U = \frac{\sqrt{m}}{\sqrt{2\pi}{\tau^{(T)}}}.$ Then for all \({\beta^{(T)}_j} \neq 0\), 
$f_L({\beta^{(T)}_j}) \leq \pi_{A}({\beta^{(T)}_j}) \leq f_U({\beta^{(T)}_j})$.
The upper bound is sharp in the sense that $\pi_A({\beta^{(T)}_j})\sim f_U({\beta^{(T)}_j})$ as $|{\beta^{(T)}_j}| \to 0$ and $\infty$. %
\end{lemma}
Thus, the slab distribution of the proposed DSS prior possesses two critical properties: (i) a polynomial behavior with degree $m-1$ near zero, satisfying the non-local condition $f({\beta^{(T)}_j}) \to 0$ as ${\beta^{(T)}_j} \to 0$, and (ii) Cauchy-like polynomial tails decaying at a rate of $({\beta^{(T)}_j})^{-2}$ (up to a logarithmic factor), which is highly desirable in high dimensional estimation. The fractional-power transformation is algebraically tractable and possesses a simple closed-form inverse, enabling efficient posterior computation using our Monte Carlo algorithm for  posterior inference which leverages the generic representation \eqref{eq:gen_neuro}. Figure \ref{fig: slab densities} visualizes the proposed slab densities and their standard counterparts. We denote each prior as \textit{exp, poly, nlp} from Examples \ref{Exa1}--\ref{Exa3}.

\begin{figure}[H]
    \centering
    \includegraphics[width=1\linewidth]{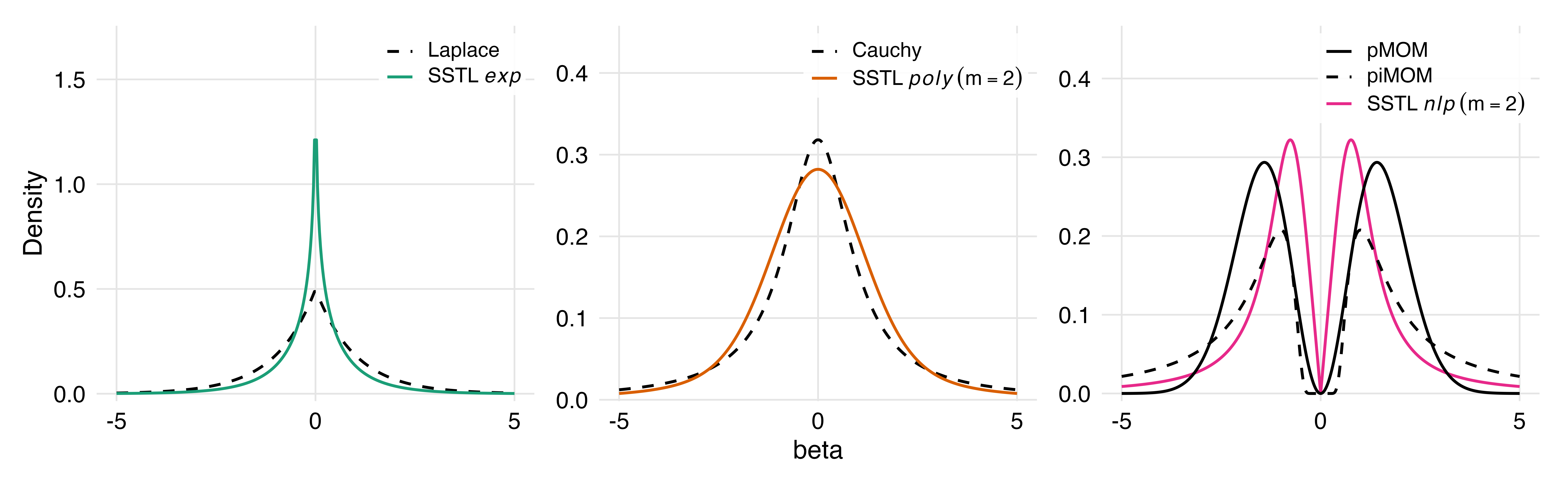}
    \caption{Comparison of prior densities of the augmented slab representations with existing standard counterparts.}
    \label{fig: slab densities}
\end{figure}
\end{exa}

\begin{exa}[DSS with global-local scale components]\label{Exa4}
In our last example we consider a small extension of the prior parameterization \eqref{eq:gen_neuro} using a latent variable representation 
of the form 
\begin{align} \label{eq:gen_neuro: 2}
{\beta^{(T)}_j} = H_{\psi^{(T)}}({v_j^{(T)}}) \times W_{{\tau_0^{(T)}}}({e_j^{(T)}}, {\tau_j^{(T)}}), \quad  \ \text{ with }
    {v_j^{(T)}}, {e_j^{(T)}}, {\tau_j^{(T)}} \overset{iid}{\sim} N(0,1) \text{ for } j=1, \ldots, p,
\end{align}    
with global scale parameter ${\tau_0^{(T)}}$ and local random scale parameters ${\tau_j^{(T)}}$. 
For instance, specifying
$H_{\psi^{(T)}}({v_j^{(T)}}) = \mathcal I({v_j^{(T)}}>{\psi^{(T)}})$ and  $W_{{\tau_0^{(T)}}}({e_j^{(T)}}; {\tau_j^{(T)}}) = {\tau_0^{(T)}} \times {\tau_j^{(T)}} \exp\{{(e_j^{(T)})^2}/m\}$
for fixed ${\tau_0^{(T)}}>0$ and $m=2,3, \ldots$, we recover the DSS model
${\beta^{(T)}_j} \iid  \Phi({\psi^{(T)}}) \delta_0({\beta^{(T)}_j}) + (1-\Phi({\psi^{(T)}}))\times \pi_A({\beta^{(T)}_j})$ with 
\begin{align}
\pi_{A}({\beta^{(T)}_j}) 
&= \frac{\sqrt{m{(\tau_0^{(T)})^m}}} {2\pi} 
\times 
\int_{{\tau_0^{(T)}}}^{\infty} \frac{\exp\{-(|{\beta^{(T)}_j}|/u)^2/2 \} }{u^{m/2+2} \sqrt{\log(|u|/{\tau_0^{(T)}})}} du.
\end{align}
which, from Example \ref{Exa2}, has polynomial tails.
Specifying instead the slab component $W_{{\tau_0^{(T)}}}({e_j^{(T)}}; {\tau_j^{(T)}}) = {\tau_0^{(T)}} \times {\tau_j^{(T)}} {e_j^{(T)}}$, the corresponding DSS prior has, similar to Example \ref{Exa1}, an exponentially-tailed slab distribution
$\pi_A({\beta^{(T)}_j}) = \frac{1}{ \pi {\tau_0^{(T)}} } K_0\left( \frac{|{\beta^{(T)}_j}|}{ {\tau_0^{(T)}}}  \right).$
\end{exa}

Lastly, we complete the Bayesian model for the target data with prior distributions for the nuisance parameters -- the intercept and residual scale, 
$$
\alpha^{(T)} \sim N(0, \tau^2_\alpha), \quad (\sigma^{(T)})^2 \sim IGam(a_{\sigma}, b_{\sigma}).
$$

\subsection{Information transferring prior}
To transfer information on the covariate effects from source data to the target data, we parameterize the covariate effect vector of each source study in terms of a bias parameter and the covariate effect in the target study,  
$$
\bm \beta^{(k)} = {\bm \beta^{(T)}} + \bm b^{(k)}.
$$
If source study $k$ is highly similar to the target data, then the bias vector $\bm b^{(k)}$ should be sparse and small in magnitude. 

Similar to the target study, we leverage the augmented representation of the DSS prior to perform inference on the zero and non-zero components of the bias vectors. Specifically, for each source dataset $k=1, \ldots, K$, the $p$ components of the bias vector have an augmented representation
\begin{equation}\label{eq:bias} %
    b^{(k)}_{j} = H_{\psi^{(k)}}\left(v^{(k)}_{j}\right) \times W_{\tau^{(k)}}\left(e^{(k)}_{j} \right), \quad
    v^{(k)}_j, e^{(k)}_j \overset{iid}{\sim} N(0,1) \text{ for }j=1, \ldots, p.
\end{equation} 
The activation and slab component   $H_{\psi^{(k)}}(\cdot)$  and $W_{\tau^{(k)}}(\cdot)$ 
are specified  according to the parameterizations outlined in  Examples \ref{Exa1}-\ref{Exa4}. The prior \eqref{eq:bias} facilitates learning of coordinate-specific zero and non-zero bias elements according to study-specific sparsity levels $1-\Phi(\psi^{(k)})$,  
\begin{equation}\label{eq:bias2}
b^{(k)}_{j} \ind (1-A_j^{(k)}) \times \delta_0(b^{(k)}_{j}) + A_j^{(k)} \times \pi_{b} (b^{(k)}_{j}\mid \psi^{(k)}, \tau^{(k)} ), \quad A_{j}^{(k)} \iid Bern(1-\Phi(\psi^{(k)})).
\end{equation}
We illustrate how to learn the sparsity level $\psi^{(k)}$ adaptively to facilitate informative source selection in Section \ref{sec: Source selection}. We complete the Bayesian model for the source data with prior distributions for the source-specific intercepts and the residual scale parameter
$$
\alpha^{(k)} \mid {\alpha^{(T)}}  \iid N({\alpha^{(T)}}, \tau_{\alpha}^2), \quad (\sigma^{(k)})^2 \iid IGam(a_\sigma, b_\sigma ).
$$

\noindent For grouped predictors, see Supplementary Section~\ref{S-sec:group-TL}.

\section{Large sample properties} \label{sec: Theory}
Before we present our algorithms for posterior inference,  
we investigate large sample properties of SSTL in the high-dimensional setting with fixed (non-random) covariate matrices. We focus on the TL prior distributions outlined in Examples \ref{Exa3}--\ref{Exa4}, and assume the residual scale $\sigma^{(k)}$ and intercept $\alpha^{(k)}$ are known for $k=T,1,\dots,K$. 

We first introduce some additional notation and assumptions on the TL prior and the unknown data-generating model that we require in the results below.
Let $n = n_T + \sum_{k=1}^K n_k$ indicate the pooled sample size of all data sources, $\Xtil = \left[ \bm X^{(T)'}, \bm X^{(1)'} ,\dots, \bm X^{(K)'} \right]'$ the stacked covariate matrix of all datasets, $\bm Z = [\bm O, \diag\{\bm X^{(1)},\ldots,\bm X^{(K)}\}']'$ the pooled source design matrix, and $\bm b = [\bm b^{(1)}{'} ,\dots, \bm b^{(K)}{'}]'$ the vector containing bias parameters of all $K$ source studies. We also define $\|\Xtil\|=\max _{1\leq j\leq p} \|\Xtil_{\cdot j} \|_2$ as the largest column norm of $\Xtil$. We assume $K$ is fixed as $n$ grows throughout this section.

For a positive integer $m$, write $[m]=\{1,\ldots,m\}$. We define $\cS = \{ j:{\beta^{(T)}_j} \ne 0 \}$ and $s=\|{\be^{(T)}}\|_0$. Further, $\Xtil_{\cS}$ denotes the submatrix of $\Xtil$ with columns indexed by $\cS$. We index $\bt$ and columns of $\bm Z$ by the pair $(k,j)\in[K]\times[p]$, where $(k,j)$ denotes position $(k-1)p+j$, i.e. $b_j^{(k)}$ is coordinate $(k,j)$ of $\bt$. We use $\cR \subset [K] \times [p]$ to index subsets of $\bt, \bm Z$ in the same fashion as for ${\be^{(T)}}, \Xtil$, and set $r=\|\bt\|_0$, $r_k=\|\bt^{(k)}\|_0$. Let ${\bm \beta^{(T)}_0}$ and $\bm b_0 $ indicate the unknown true regression and bias parameters. Their supports are written as $\cS_0$ and $\cR_0$ respectively, each with size $s_0, r_0$. For each source, let $\cR_{0k} = \{ j: (k,j) \in \cR_0\}$ and $r_{0k}=|\cR_{0k}|$. We assume $s_0\geq1$, and set $s_\star = \max\{s_0,r_0\}$.

Let $\mathcal D_n=\{\cD^{(T)},\cD^{(1)},\dots,\cD^{(K)}\}$ and $\Pi(\cdot\mid\mathcal D_n)$ denote the posterior distribution. Probability and expectation under the true data-generating distribution are denoted by $\mathbb P_0$ and $\mathbb E_0$. 
Lastly, as in Castillo et al. \citep{castillo2015bayesian}, the uniform compatibility number and the smallest scaled singular value of $\Xtil$ are
\[
\phi_1(t) = \underset{\bm \beta:1 \leq s \leq t}{\inf} \frac{\|\Xtil\bm \beta\|_2  s^{1/2}}{\| \Xtil \| \|\bm \beta\|_1}, \qquad \phi_2(t) = \underset{\bm \beta:1 \leq s \leq t}{\inf} \frac{\| \Xtil \bm \beta\|_2}{\|\Xtil\| \|\bm \beta\|_2}.
\]

\subsection{General Contraction Theory}\label{theory:1}
{To simplify the presentation, we focus in this subsection on the linear outcome model}.
We make the following assumption on the TL hyperparameters:
\begin{enumerate}[label=(P-A\arabic*)]
\item \label{prior: A lambda}
$\omega^{(k)} = 1-\Phi(\psi^{(k)}) \ind Beta(1, p^{a_k})$ with $a_k>1$ for $k=T, 1, \ldots, K$, with $\psi^{(k)}$ defined in \eqref{eq:bias} and  \eqref{eq:gen_neuro}. 

\item \label{prior: A tau}
For each of the slab distributions \textit{exp}, \textit{poly}, \textit{nlp} in Examples \ref{Exa3} and \ref{Exa4}, assume:
\begin{itemize}
\item[(\textit{exp})] For each data-source $k=T,1,\dots,K$ the scale parameter $\tau^{(k)}$ satisfies $\tau^{(k)} \in \left [ \sqrt{n} / (L_0\|\bm X^{(k)} \|), ~ p^{L_1}/\|\bm X^{(k)}\| \right ]$ for some constants $L_0,L_1>0$.

\item[\textit{(poly, nlp)}] For each data-source $k=T,1,\dots,K$, $\tau^{(k)} \leq p^{L_2}/\|\bm X^{(k)}\|$ for fixed $L_2>0$. 

\end{itemize}
\end{enumerate}
\noindent 
Condition \ref{prior: A lambda} imposes a Beta prior for the prior inclusion probability $1-\Phi(\psi)$ in the spike function $H_{\psi}$ in  \eqref{eq:bias} and  \eqref{eq:gen_neuro}. 
This is a standard condition  for sparse regression with DSS priors \cite{castillo2015bayesian} that ensures the model introduces sufficient sparsity on the supports $\cS$ and $\cR$.
Condition \ref{prior: A tau} is also standard for \textit{exp}-type prior \citep{castillo2015bayesian, jeong2021nuisance}.  The order of the hyper-parameter $\tau^{(k)}$ in \ref{prior: A tau} determines the bound on the signal strength of the true ${\be^{(T)}_0}$ below. Since $L_2$ can be set sufficiently large, the condition is very mild on \textit{poly} and \textit{nlp}. 

We now state assumptions on the experimental design and the unknown ${\bm \beta^{(T)}_0}$ and $\bt_0$ which are consistent with standard assumptions in the literature 
\citep{castillo2012needles, castillo2015bayesian, gao2020general, jeong2021nuisance}.
\begin{enumerate}[label=(A\arabic*)]
\item (Sparsity) \label{assump: A Sparsity}
For each dataset $k=T, 1, \ldots, K$, 
we assume $n_k = o(p)$ as $n\to +\infty$, and 
$s_0 \log(p) = o(n_T)$ and 
$r_{0k} \log p = o(n_k)$ for all source studies $k\geq 1$.

\item (Signal size) \label{assump: A Signal Size}
For each of the three slab distributions  (\textit{exp}, \textit{poly}, \textit{nlp}) assume:
\begin{itemize}
\item[(\textit{exp})] $\underset{1 \le j \le p}{\max} \: |\beta^{(T)}_{0j}| \lesssim \tau^{(T)}\log(p)$ and $\underset{1 \le k \le K, 1 \le j \le p}{\max} \, \: |b^{(k)}_{0j}| \lesssim \min_{k} \tau^{(k)}  \log(p)$. 
\item[(\textit{poly}), (\textit{nlp})]  $\underset{1 \le j \le p}{\max} \: |\beta^{(T)}_{0j}| \lesssim \tau^{(T)}p^{L_\beta}$ and $\underset{1 \le k \le K, 1 \le j \le p}{\max} \, \: |b^{(k)}_{0j}| \lesssim \min_{k} \tau^{(k)} p^{L_b}$ for fixed $L_\beta,L_b>0$.
\end{itemize}

\item (Design matrix) \label{assump: A Design Matrix}
There exists \(K_{\mathrm{sep}} \in (0, 1]\) such that for sufficiently large $n$, for all supports $\cS$ and $\cR$ satisfying \(|\cS|\le C_\beta s_\star\), \(|\mathcal R|\le C_b s_\star\) for sufficiently large $C_\beta, C_b$, and every $\bu \in \bbR^{|\cS|}$, $\bm v \in \bbR^{|\cR|}$, 
the design matrices $\Xtil$ and $\bm Z$ satisfy 
\begin{equation} \label{eq:C6assump}
    \|\Xtil_\cS \bu + \bm Z_\cR \bm v \|_2^2 \geq
    K_{\rm sep}(\|\Xtil_\cS \bu \|_2^2 + \|\bm Z_\cR \bm v \|_2^2).
\end{equation}

\end{enumerate}
 
Condition \ref{assump: A Signal Size} is required in the general approach to establish posterior contraction rates for $\bm \beta^{(T)}$ involving the additional bias $\bm b$. It ensures sufficient prior mass of the Kullback-Leibler balls around $\bm \beta^{(T)}_0$ and $\bm b_0$. Condition \ref{assump: A Design Matrix} ensures that the individual effects of $\be^{(T)}_0$ and $\bt_0$ are identifiable. 
The following theorem shows that, as $n$ becomes large, the TL posterior distribution of $\be^{(T)}$ given $\cD_n$ places vanishing mass on models $\cS$ that exceed size $s_\star=\max\{s_0,r_0\}$ by more than a constant factor.
\begin{theorem}[Target Dimension Control] \label{thrm: Dimension}
Suppose that the priors from Examples \ref{Exa3} and \ref{Exa4} satisfy
\ref{prior: A lambda}--\ref{prior: A tau} and that conditions \ref{assump: A Sparsity}--\ref{assump: A Design Matrix} hold.   
There exists a constant $M_1>0$ such that
    $$
    \mathbb{E}_0 \Bigl[\Pi \Bigl( \be^{(T)}: s > M_1 s_\star \, \bigm| \, \cD_n \Bigr) \Bigr] = o(1) \qquad \text{ as } n \to +\infty.
    $$
Moreover, if $r_0 \lesssim 1$, then the result holds with $s_\star$ replaced by $s_0$.
\end{theorem}
The next theorem establishes posterior contraction rates for ${\bm \beta^{(T)}}$ and the mean outcome around the corresponding true values with respect to the $\ell_1$ and $\ell_2$ norms.    
\begin{theorem}[General Contraction] \label{thrm: Contraction}
Suppose the same conditions as in Theorem \ref{thrm: Dimension} hold. \\
(i) There exist constants $M_1, M_2>0$ such that, as $n \to +\infty$,
\begin{equation}
\begin{aligned}
            \mathbb{E}_0 \Bigl[\Pi \Bigl( \| \be^{(T)} - \be^{(T)}_0 \|_2 > \frac{M_2 \sqrt{s_\star \log p}}{\phi_2(M_1 s_\star + s_0) \| \Xtil\|} \, \bigm| \,\mathcal{D}_n \Bigr) \Bigr] &= o(1), \\
            \mathbb{E}_0 \Bigl[\Pi \Bigl( \| \be^{(T)} - \be^{(T)}_0 \|_1 > \frac{M_2 s_\star \sqrt{ \log p}}{\phi_1(M_1 s_\star + s_0) \| \Xtil\|} \, \bigm| \,\mathcal{D}_n \Bigr) \Bigr] &= o(1), \\
            \mathbb{E}_0 \Bigl[\Pi \Bigl( \| \Xtil(\be^{(T)} - \be^{(T)}_0) \|_2 > M_2 \sqrt{s_\star \log p} \, \bigm| \,\mathcal{D}_n \Bigr) \Bigr] &= o(1) \text{ and } \\
            \mathbb{E}_0 \Bigl[\Pi \Bigl( \| \bm Z (\bt - \bt_0) \|_2 > M_2 \sqrt{s_\star \log p} \, \bigm| \, \mathcal{D}_n\Bigr) \Bigr] &= o(1).
        \end{aligned}
    \end{equation}
(ii) If $r_0 \lesssim 1$, then the result in (i)  
holds with $s_\star$ replaced by $s_0$.     
\end{theorem}

These results can be regarded as an extension of the results in Castillo et al.~\citep{castillo2015bayesian} to the TL setting. Compared to Castillo et al., who focused on the Laplace slab prior which has similar properties to the \textit{exp} slab, we also establish these results for the \textit{poly} and \textit{nlp} slabs, under weaker signal size assumptions than the \textit{exp} slab.

\subsection{Theory on Transfer Learning Model}
\label{sec:TL theory}
We now show, under a modified set of conditions, that SSTL can achieve faster posterior contraction than target-data only analysis. 
To keep the presentation compact, we focus on the \textit{exp} slab model from Example \ref{Exa4} in this setting. Similar results can also be obtained for the \textit{poly} and \textit{nlp} slabs with minor modifications to the regularity conditions. Motivated by our real data applications in Section~\ref{sec: Real Data}, we extend our theory to linear regression with potential missing outcomes, which also covers accelerated failure time models (see example (iii) in Section \ref{sec:outcome_model}).

We first introduce some additional notation. Let 
\( \|\Xtil\|_\star=\max_{k\in\{T,1,\ldots,K\}} \|\bm X^{(k)}\| \), and for each $j\in[p]$, \( \neff_j=n_T+\sum_{k:(k,j)\notin\cR_0 } n_k \) denotes the coordinate-wise effective sample size. In this subsection, we assume a common slab scale parameter $\tau^{(k)}=\tau_B$ for the source studies $k=1,\ldots,K$. 
Let $C_\ell>0$ be the universal constant guaranteed by Lemma \textcolor{blue}{S8}. We make the following minor modifications to the hyperparameters of our TL prior:

\begin{enumerate}[label=(P-B\arabic*)]
    \item \label{prior: B lambda}
    $\omega^{(T)} =  1-\Phi(\psi^{(T)}) \sim \mbox{Beta}(1, c_T p^{a_T})$ and $\omega^{(k)} =  1-\Phi(\psi^{(k)}) \ind Beta(1, c_B p^{a_B})$ for $k=1,\dots,K$  for any constants \(c_T,c_B>0\),   $a_T > 1+C_\ell$, and $a_B > a_T+2C_\ell+1$. 

    \item \label{prior: B tau}
    $\tau^{(T)}=p^{L_3} /(c_\tau\|\Xtil\|_\star)$ and $\tau_B=p^{L_3}/\|\Xtil\|_\star$ for some fixed $c_\tau>0, L_3 \ge 1$.
\end{enumerate}
\ref{prior: B lambda} is a technical condition to prove Theorem \ref{thrm: Consistency} below, which is used to bound the marginal probabilities of models $\cS, \cR$ that are subsets or supersets of the true model $\cS_0, \cR_0$. \ref{prior: B tau} fixes the scale parameters proportional to the upper bound of the range in \ref{prior: A tau}. We next state the set of conditions required to evaluate the efficiency of SSTL compared to standard single--study DSS models.

\begin{enumerate}[label=(B\arabic*)]
\item (Sparsity) \label{assump: B Sparsity}
In addition to Condition \ref{assump: A Sparsity}, assume $s_\star \log \log p = o(\log p)$.

\item (Sparse Riesz condition) \label{assump: B Design Matrix}
There exist constants $0<\underline{\kappa} \leq \overline{\kappa} < \infty$ such that for each $C>0$, there is an $N_C \in \mathbb N$ such that for $n\geq N_C$ and every $\cA\subset[p]$ with $|\cA| \leq Cs_\star$, 
\begin{align}
    \underline{\kappa} n_k \|\bu\|_2^2 \leq \|\bm X^{(k)}_\cA \bu\|_2^2 \leq \overline{\kappa} n_k \|\bu\|_2^2 \quad \forall \; \bu \in \bbR^{|\cA|}, k=T,1,\dots,K.
\end{align}

\item (Signal Size) \label{assump: B Signal Size}
The true bias and effects satisfy $\| \be^{(T)}_{0,\cS_0} \|_1 / \tau^{(T)} + \sum_{k=1}^K \| \bm b^{(k)}_{0,\cR_{0k}} \|_1 / \tau_B = o(\log p)$. Furthermore, there are fixed constants $B_\beta$ and $B_b$, with $B_\beta>4(K+1)(a_T+C_\ell+L_3-1)/(\rho \underline\kappa)$ and $B_b>4(K+1)(a_B+C_\ell+L_3-1)/(\rho \underline\kappa)$, such that
$\underset{j\in\cS_0}{\min} \, \neff_j(\beta^{(T)}_{0j})^2\ge B_\beta\log p$ and $\underset{(k,j)\in\cR_0}{\min}\frac{n_Tn_k}{n_T+n_k}(b_{0j}^{(k)})^2\ge B_b\log p$ for $\cR_0 \neq \varnothing$.

\item \label{assump: B Censor} (Censoring)
Assume $p(y_i^{(k)} \mid \bx_i^{(k)},c_i^{(k)}=0,\mathcal C_i^{(k)}=\mathcal C) = p(y_i^{(k)}\mid \bx_i^{(k)},y_i^{(k)}\in \mathcal C)$ for each $i,k$ and $\mathcal C \subseteq \bbR$. Further, define $\bm D_c^{(k)}=\operatorname{diag}(c_1^{(k)},\dots,c_{n_k}^{(k)})$. There exists $\rho\in(0,1]$ such that, for each $C>0$ and $k=T,1,\dots,K$, with probability tending to one,
\begin{equation}\label{eq: B censor ER}
 (\bm X^{(k)}_\cA)'\bm D_c^{(k)}\bm X^{(k)}_\cA
 \succeq\rho(\bm X^{(k)}_\cA)'\bm X^{(k)}_\cA \quad \forall \cA\subset[p] \text{ with } |\cA|\le Cs_\star. 
\end{equation}
\end{enumerate}

\noindent Condition \ref{assump: B Sparsity} is required to prove variable selection consistency, giving bounds on the ratio of marginal likelihoods. 
Condition \ref{assump: B Design Matrix} is an asymptotic sparse eigenvalue condition commonly considered in the high-dimensional literature  \citep{zhang2008sparsity}. Condition \ref{assump: B Signal Size} imposes both upper and lower limits on the true signal size. Together with \ref{prior: B tau}, the upper bound required is $c_\tau\| \be^{(T)}_0 \|_1+\sum_{k=1}^K\|\bm b_0^{(k)}\|_1=o(p^{L_3}\log p/\sqrt{n_{\max}})$, where $n_{\max} = \max_{k=T,1,\dots,K} n_k$, which is very mild if ${L_3}$ is sufficiently large. The lower bounds are common beta-min conditions required for variable selection consistency. Notably, each $\beta^{(T)}_{0j}$ only needs to be of order $\sqrt{\log p / n_j^{\rm eff}}$, which allows the identification of smaller signals  compared to the classical order $\sqrt{\log p/n_T}$ in the single study literature \citep{buhlmann2011statistics}. The nonzero bias $b_{0j}^{(k)}$ for each source study $k$ in \ref{assump: B Signal Size} should be at least of order $\sqrt{\log p (n_k^{-1}+n_T^{-1})}$, which is comparable to conditions for single study Bayesian DSS methods when $n_k \gtrsim n_T$.
Condition~\ref{assump: B Censor} allows for noninformative left, right and interval censoring and requires that 
censoring does not remove too much information. Particularly, if the covariates have bounded empirical fourth moments, then setting  $\mathcal A = \{j\}$ in \ref{assump: B Design Matrix} and \ref{assump: B Censor} implies that $\sum_{i} c^{(k)}_i \gtrsim n_k$, i.e. at least a constant fraction of the outcomes is observed in each dataset. The following theorem shows that the support of the TL posterior contracts around the true model as $n$ diverges.
\begin{theorem}[Support Recovery] \label{thrm: Consistency}
Consider the \textit{exp} TL prior with hyperparameters satisfying
\ref{prior: B lambda}--\ref{prior: B tau}. Suppose that conditions ~\ref{assump: B Sparsity} -- \ref{assump: B Censor} hold. Then the posterior distribution satisfies
\begin{align}
    \mathbb E_0\Pi((\cS, \cR) \ne (\cS_0, \cR_0) \mid \cD_n)=o(1) \text{ as } n \to +\infty.
\end{align}
\end{theorem}
\noindent The next theorem expresses the contraction rate of SSTL in terms of efficiency gains ($\neff$) compared to the optimal rate of a target--only analysis with DSS priors for $\be^{(T)}$. 
\begin{theorem} [TL--efficient Contraction Rates]
\label{thrm: TL contraction}
Suppose the conditions from Theorem \ref{thrm: Consistency} hold. Then there exists a constant \(M_3\) such that 
\begin{equation}
  \mathbb E_0\Pi \left( \sum_{j\in \cS_0}\neff_j(\beta^{(T)}_j-\beta^{(T)}_{0j})^2>M_3 s_0\log p\ \middle|\ \mathcal{D}_n \right) = o(1) \text{ as } n \to +\infty. \label{eq:weighted_conclusion}
\end{equation}
Consequently, as $n \to +\infty$
\begin{equation}\label{eq:l2_conclusion}
\begin{aligned}
    \mathbb E_0 \Pi\left\{\|\be^{(T)} - \be^{(T)}_0\|_2 >
  \sqrt{ \frac{M_3 s_0\log p}{\min_{j\in \cS_0}\neff_j} } \ \middle|\ \mathcal{D}_n \right\} &= o(1), \\
  \mathbb E_0 \Pi\left\{\|\be^{(T)} - \be^{(T)}_0\|_1 >
  \sqrt{ \frac{M_3 s_0^2\log p}{\min_{j\in \cS_0}\neff_j} } \ \middle|\ \mathcal{D}_n \right\} &= o(1).
\end{aligned}
\end{equation}
\end{theorem}
\noindent 
Equation \eqref{eq:weighted_conclusion} shows that the efficiency gain of SSTL for each covariate $j \in \cS_0$ depends on the sample size of all source studies $k$ with $b^{(k)}_{0j}=0$, i.e. the efficiency is proportional to the source-to-target homogeneity level. Since $\neff_j \geq n_T$, Theorem \ref{thrm: TL contraction} shows that the contraction rate of SSTL is never worse than the rate of a single-study analysis with DSS prior irrespective of $\mathcal R_0$, thus preventing negative information transfer. The rate in Theorem \ref{thrm: TL contraction} differs from that of Zhang et al.~\citep{CONCERT} who obtain \eqref{eq:l2_conclusion} with $n_T+\sum_{k \in \mathcal W} n_k$ where $ \mathcal W = \{k>0 \mid \exists j: \beta^{(T)}_{0j} \neq 0 \text{ and } b^{(k)}_{0j}=0 \}$ under a linear model setting. However, Zhang et al. work under the stronger assumption $\neff_j \asymp n$, which would substantially improve the rates of our results in \eqref{eq:l2_conclusion}, replacing $\min_{j\in \cS_0} \neff_j$ by $n$. We next provide an asymptotic characterization of the complete posterior distribution. Consider the oracle model with known supports \(\cS_0\) and \(\cR_0\), and let \(\bm W_0=[\Xtil_{\mathcal S_0},\bm Z_{\mathcal R_0}]\) denote its design matrix. Let \(\hat{\be}^{(T)}_{\cS_0}\) denote the oracle maximum likelihood estimator of the target coefficients and $\bm J_n^{-1}$ the corresponding block of the inverse Fisher information matrix evaluated at $\be_{0,\cS_0}^{(T)}$.

\begin{theorem}[Bernstein-von Mises]
\label{thrm: BvM}
Suppose the conditions from Theorem~\ref{thrm: Consistency} hold. Let $\bP_0$ denote the projection matrix onto the column space of $\bm W_0$. Assume that $\underset{1\leq i\leq n}{\max} (\bP_0)_{ii} (\log p)^3 \rightarrow 0$, then the posterior admits the following approximation,
\begin{equation}
    \bbE_0 \| \Pi(\be^{(T)} \in \cdot \mid \cD_n) - \mathcal N(\hat{\be}^{(T)}_{\cS_0}, \bm J_n^{-1}) \otimes \bm\delta_{0,\cS_0^c} \|_{\rm TV} = o(1).
\end{equation}
\end{theorem}

Theorem~\ref{thrm: BvM} shows that the posterior distribution of $\be^{(T)}$ behaves like an oracle model with knowledge of the true set of predictors $\cS_0$, and the set of informative source studies for each predictor. Specifically, SSTL attains the same asymptotic efficiency as the oracle model without prior knowledge of either set. The following corollary clarifies the resulting efficiency gains %
in uncertainty quantification.

\begin{corollary} \label{coro:BvM}
    Let $\mathcal{C}^\alpha_j$ denote the marginal $1-\alpha$ equal-tailed credible interval for $\beta_j^{(T)}$. Under the conditions of Theorem~\ref{thrm: BvM}, $(\bm J_n^{-1})_{jj} \asymp 1/\neff_j$ for each $j\in \cS_0$, and consequently,
\begin{equation}
\bbP_0(\beta_{0j}^{(T)}\in \mathcal{C}^\alpha_j) =1-\alpha+o(1), \text{ and }
|\mathcal{C}^\alpha_j| \asymp_P(n_j^{\mathrm{eff}})^{-1/2}.
\end{equation}
\end{corollary}
\noindent 
Thus, SSTL credible intervals achieve asymptotic nominal frequentist coverage with length of order $(\neff_j)^{-1/2}$, which improves upon the single-study order $n_T^{-1/2}$. 

\section{Selection of informative sources} \label{sec: Source selection}
Within our augmented DSS framework \eqref{eq:bias}, 
the global hyperparameter $\psi^{(k)}$ -- assumed to follow a prior  $1-\Phi(\psi^{(k)}) \sim Beta(1, \lambda^{(k)} )$ with $\lambda^{(k)}= c_k p^{a_k}$
--  controls the sparsity of the source-specific bias vector $\bm b^{(k)}$ through the prior probability 
$ \omega^{(k)} = \pi(b^{(k)}_{j} \neq 0)$ of a non-zero bias for covariate $j$ in source study $k$. 
This probability $\omega^{(k)}$ quantifies the prior information on the overall similarity between source dataset $k$ and the target data, as $b^{(k)}_{j} = 0$ is equivalent to the $j$-th covariate having the same effect in both datasets. Large values of $\psi^{(k)}$  therefore correspond to strong prior beliefs that the covariate effects in source study $k$ and the target population will be very similar, i.e. $\bm \beta^{(k)} \approx \be^{(T)}$, thereby maximizing information borrowing.

Since the true similarity between the covariate effects $\be^{(T)}$ and $\bm \beta^{(k)}$ of the target and source populations is {\it a priori} unknown, the pre-specification of the parameters of the Beta prior distributions can be undesirable in practice and may lead to suboptimal or potentially negative information transfer. To address this issue, we directly estimate the hyperparameters $\bm \lambda =(\lambda^{(T)}, \lambda^{(1)}, \ldots, \lambda^{(K)})$ via Empirical Bayes (EB), maximizing the marginal likelihood (see Section \ref{S-sec: SAEM EB} for computational details) given by
\begin{align}\label{eq:emp:Bay}
\widehat {\bm \lambda} &\in \argmax_{ \bm \lambda >0 }  p_{\bm \lambda}(\mathcal D_n), \quad \text{ where }\\
p_{\bm\lambda}(\mathcal D_n) &= \int p(\mathcal D_n\mid\bm\omega) \prod_{k\in\{T,1,\ldots,K\}} \lambda^{(k)}(1-\omega^{(k)})^{\lambda^{(k)}-1}
\,d\bm\omega,\nonumber
\end{align}
where $p(\cD_n \mid \bm \omega)$ is the marginal likelihood with other model parameters integrated out.
This approach can be viewed as a data-driven source selection procedure by allowing the data to determine the sparsity level for each bias term $\bm b^{(k)}$. The model adaptively scales the degree of information borrowing based on the similarity of each source to the target.

\section{Posterior inference} \label{sec: Posterior Inference}
Markov Chain Monte Carlo (MCMC) is used to approximate the posterior distribution of our Bayesian TL model. We use the latent Gaussian representations \eqref{eq:gen_neuro} and \eqref{eq:bias} for our DSS TL prior to construct a tuning-free MCMC algorithm that is applicable with any outcome distribution $p_{\bm \sigma^{(k)}}(y^{(k)}_i\mid \mu^{(k)}_i)$ in \eqref{outcome:distribution}. As our algorithm utilizes slice sampling, we will briefly review the closely related elliptical slice sampling (ESS) \citep{ESS}.

The ESS algorithm can be used to sample from distributions of the form $g(\bm \theta) \propto L(\bm \theta) N(\bm \theta \mid \bm \mu, \bm \Sigma)$ with a normal prior and generic likelihood $L(\bm \theta)$.
We can introduce a latent  variable $U$ with joint distribution
$g_{(\bm \theta, U)}(\bm \theta, U) \propto \mathcal I\{ U \leq L(\bm \theta)\} N(\bm \theta \mid \bm \mu, \bm \Sigma)$ and marginal distribution  $g(\bm \theta)$. Sampling from $g(\bm \theta)$ can therefore be implemented via a vanilla Gibbs sampler on the augmented parameter space $(\bm \theta, U)$ with full conditionals  
\begin{align}\nonumber
g(U|\bm \theta) = Unif(U\mid 0, L(\bm \theta))  \quad \text{ and } 
g(\bm \theta \mid U) \propto N(\bm \theta \mid \mu, \Sigma) \mathcal I(\bm \theta \in \mathcal A_U), 
\end{align}
where $\cA_U = \{ \bm \theta \mid L(\bm \theta) \geq  U \}.$ 
Instead of drawing at each MCMC iteration $t$ a new $\bm \theta^{(t)}$ from the prior restricted to $\cA_{U^{(t)}}$ 
one can use the fact that
for any angle $\xi \in [\xi_0, \xi_0 + 2\pi]$
\begin{align}\label{eq:ESS}
\bm \theta^{\star}_{\xi}
= \bm \mu + \cos(\xi) \times (\bm \theta^{(t-1)} -\bm \mu)
+ \sin(\xi)\times (\bm \nu -\bm \mu) \sim N(\bm \mu, \bm \Sigma),
\end{align}
whenever  
$\bm \nu, \bm \theta^{(t-1)} \ind N(\bm \mu, \bm \Sigma)$.
Hence, sampling an angle $\xi^{(t)}$ such that 
$\bm \theta^{\star}_{\xi} \in \mathcal A_{U^{(t)}}$ 
yields a valid draw from $g(\bm \theta \mid U^{(t)})$. Since $U^{(t)} \leq  L(\bm \theta^{(t-1)})$, at least one angle $\xi ^{(t)}=0$ exists such that 
$\bm \theta^{\star}_{0} \in \mathcal A_{U^{(t)}}.$ $\xi^{(t)}$ can be efficiently sampled via the shrinkage interval algorithm of \cite{neal2003slice}.

Setting $\bm \theta = (\bm e^{(k)}, \bm v^{(k)})_{k=T,1,\dots,K} \in \mathbb R^{2p(K+1)}$, with $\bm \psi = (\psi^{(k)})_{k=T,1,\dots,K}$,  $\bm \sigma = (\sigma^{(k)})_{k=T,1,\dots,K}$ and $\bm \tau = (\tau^{(k)})_{k=T,1,\dots,K}$ fixed, we could directly apply ESS to obtain, for any outcome model  $p_{\bm \sigma^{(k)}}(y^{(k)}_i\mid \mu^{(k)}_i)$,  posterior samples for ${\bm \beta^{(T)}}, \bm b^{(1)}, \ldots, \bm b^{(K)}$.
In high dimensional models, values of $\theta^{\star}_{\xi}$ on the ellipse \eqref{eq:ESS} belonging to $\mathcal A_{U^{(t)}}$ are highly constrained towards angles close to $\xi^{(t)}=0$ (i.e. $\bm \theta^{(t)} \approx \bm \theta^{(t-1)}$), which leads to high autocorrelation and poor mixing. 
To address this issue, we propose an MCMC algorithm that incorporates ESS within a Gibbs sampler. Since the latent variables are independent under the prior, the full conditional distribution of a parameter block $\bm\theta_\cA$  can simply be sampled with ESS via its prior and the full model likelihood without conditioning. In Supplementary Section~\ref{S-sec:comp_demands}, we illustrate a computational trick that allows the cost of updating the full parameter to be approximately the same regardless of the size of each block.
We thus propose a Gibbs algorithm that samples each $(v_j^{(k)}, e_j^{(k)})$ from their full conditional distribution
using a single ESS-step. 

In addition, we found that giving $\bm\tau$ a half-Normal prior instead of fixed values results in better mixing and overall accuracy of the model, thus we adopt this setting in our empirical evaluations. For each study $k$, we obtain $\tau^{(k)}$ and $\psi^{(k)}$ by applying the transformations $z\mapsto\sigma_\tau |z|$ and $h_k(z)=\Phi^{-1}\{\Phi(z)^{1/\lambda^{(k)}}\}$, respectively of independent standard normal variables. We perform the ESS updates in these latent Gaussian states.

\subsection{Accelerated mixing \& convergence}

While the ESS-within-Gibbs algorithm itself admits a straightforward valid posterior sampler, some aspects of SSTL can lead to mixing issues. To overcome these issues and ensure convergence, we incorporate three additional sampling steps in the MCMC algorithm. Here we describe sampling for the indicator activation models outlined in Examples \ref{Exa3}-\ref{Exa4}. Details for the corresponding MCMC algorithm for the ReLU activation models presented in Examples \ref{Exa1}-\ref{Exa2} are slightly modified and provided in Supplementary Section \ref{S-sec:MCMC_relu}.
\medskip

\noindent \textbf{Joint Collapsed Sampling of $\be^{(T)}$ and $\bt$.} 
The likelihood of each source study depends on the target effect $\be^{(T)}$ and the bias $\bt^{(k)}$ only through the sum $\be^{(T)} + \bt^{(k)}$. Geometrically, this creates a ridge in the likelihood along $\be^{(T)} + \bt^{(k)}$, and the proposal ellipse of ESS often aligns poorly with this geometry. At any given iteration in the sampler, define the active set $\cS^{(k)} \coloneqq \{j \in [p]: v_j^{(k)} > \psi^{(k)}\}$ for study $k=T,1,\dots,K$. To move across this ridge and the discrete support boundaries simultaneously, we perform $M$ joint Metropolis–Hastings (MH) updates of $(\be^{(T)}, \bt)$, each
on a randomly chosen subset $\cB \subseteq [p]$ in the marginal parametrization of the posterior,
\begin{equation} \label{eq:MH_target}
    \begin{aligned} 
        &\Pi_n(\be^{(T)}_\cB, \bt_\cB \mid \be^{(T)}_{\cB^c}, \bt_{\cB^c}, \bm\tau, \bm\alpha, \bm\sigma, \cD_n) \propto L(\be^{(T)},\bt) \times \\
        \quad &\big( \pi(\cS^{(T)}) \, \delta_{\bm 0}(\beta^{(T)}_{\bar {\cS}^{(T)} \cap \cB})  \prod_{j \in \cS^{(T)} \cap \cB} \pi_A(\beta^{(T)}_j) \big) \prod_{k=1}^K \big( \pi (\cS^{(k)}) \, \delta_{\bm 0}(b^{(k)}_{\bar {\cS}^{(k)} \cap \cB})
        \prod_{j \in \cS^{(k)}\cap \cB} \pi_A\!(b_j^{(k)}) \big).
    \end{aligned}
\end{equation}
Where $\pi(\cS^{(k)})$ indicates the marginal prior of selecting $\cS^{(k)}$, and $\bar \cS^{(k)} \coloneqq \{j \in [p]: j \notin \cS^{(k)}\}$. Given $\cB$, we use a mixture of $t_3$-distributions 
to approximate the posterior for $({\be^{(T)}_\cB}, \bt_\cB) \sim q(\cdot)$ as the proposal distribution for each MH update (details in Section \ref{S-sec:MH_proposal}).

Following the above update in the collapsed state, an accepted draw is transformed back into the latent space by setting $e_j^{(T)} = W^{-1}_{\tau^{(T)}}( \beta_j^{(T)})$ and $e_j^{(k)} = W^{-1}_{\tau^{(k)}}(b_j^{(k)})$ for active coefficients, while $e_j^{(k)} \sim N(0,1), k=T, 1, \ldots, K$ for inactive coefficients. 
If the support $\cS^{(k)}$ of a study was altered after these updates, we draw $(\bm v^{(k)}, \psi^{(k)}) \sim \pi(\bm v^{(k)}, \psi^{(k)} \mid \cS^{(k)})$, otherwise we retain these parameters.

\noindent \textbf{Sampling the scale parameters.} The parameters $\tau^{(k)}$ and $\bm e^{(k)}$ of the transformation $W_\tau^{(k)}(e^{(k)}_j)$ in \eqref{eq:gen_neuro} and \eqref{eq:bias} are tightly coupled and difficult to sample efficiently with alternating conditional updates in the Gibbs setting. We address this issue using an interweaving strategy similar to \cite{yu2011interweaving} and pair the non-centered ESS-within-Gibbs update with a centered update of the full conditional of $\bm \tau$ in the marginal parametrization
\begin{equation} \label{eq:slice_tau_f}
    \pi(\tau^{(T)} \mid \be^{(T)}, \bt^{(k)}, \cS^{(T)}, \cD_n ) \propto \pi(\tau^{(T)}) \prod_{j \in \cS^{(T)}} \pi_A({\beta^{(T)}_j} \mid \tau^{(T)}).
\end{equation}
Analogously $\pi(\tau^{(k)} \mid  \be^{(T)}, \bt^{(k)}, \cS^{(T)}, \cD_n) \propto \pi_\tau(\tau^{(k)}) \prod_{j \in \cS^{(k)}} \pi_A(b_j^{(k)} \mid \tau^{(k)})$ for each source study $k = 1, \dots, K$. 
We use slice sampling to sample from these full conditional distributions. After updating $\bm\tau$, the latent variables $e_j^{(k)}$ are then reconstructed via $e_j^{(T)} = W_{\tau^{(T)}}^{-1}({\beta^{(T)}_j})$ for $j \in \cS^{(T)}$ and $e_j^{(k)} = W_{\tau^{(k)}}^{-1}(b_j^{(k)})$ for $j \in \cS^{(k)}$.
\medskip

\noindent \textbf{Renewal step.} To decouple the dependence between the random variables $\bm v, \bm\psi$ in the activation function $H_{\psi}(v)=\mathcal I(v>\psi)$ in \eqref{eq:gen_neuro} and \eqref{eq:bias}, we apply at the end of each MCMC iteration with probability $\varepsilon \in (0,1]$ a regeneration to the full set of model parameters: \\
(a) Update $\bm v, \bm \psi$ given $\{\cS^{(k)}\}_{k=T,1,\dots,K}$. First sample $1-\Phi(\psi^{(k)}) \sim Beta(1+|\cS^{(k)}|, \lambda^{(k)} + p - |\cS^{(k)}|)$ for $k=T,1,\dots,K$. Then, simulate $v_j^{(k)}$ from $N(0,1) \, \mathcal I(v_j^{(k)} > \psi^{(k)})$ if $j \in \cS^{(k)}$ and from $N(0,1) \, \mathcal I(v_j^{(k)} \leq \psi^{(k)})$ if $j \notin \cS^{(k)}$. \\
(b) Next, perform one joint ESS update of $\bm\psi$ from its full conditional posterior distribution via the ESS algorithm. \\
(c) If $\cup_{k=T,1,\dots,K} \; \cS^{(k)} = \varnothing$, resample the full latent state $(\bm e, \bm v,\bm \psi, \bm\tau)$ from its prior conditional on $\cup_{k=T,1,\dots,K} \; \cS^{(k)} = \varnothing$. 
In summary, the renewal step consists of: 
\begin{align}
        (\bm v, \bm \psi) &\sim \prod_{k=T,1,\dots,K} \pi(\bm v^{(k)}, \psi^{(k)} \mid \cS^{(k)}) \label{eq:renewal_1} \\ 
        \bm\psi &\sim \Pi_n(\cdot\mid \bm e, \bm v, \bm\tau, \bm\alpha, \bm\sigma, \cD_n) \label{eq:renewal_2} \\ 
        (\bm e, \bm v, \bm\psi, \bm\tau) &\sim p(\cdot \mid \cS^{(T)},\cS^{(1)},\dots,\cS^{(K)}) \text{ if } \bigcup_{k=T,1,\dots,K} \cS^{(k)} = \varnothing \label{eq:renewal_3}
\end{align}
The full algorithm is described in Algorithm~\ref{alg:ESS_ext}. The following theorem illustrates that the proposed sampling algorithms converge exponentially fast to the posterior for a wide range of regression models, so long as its likelihood is uniformly bounded.
\begin{theorem}[Uniform Ergodicity]
\label{thrm:ergodicity}
    Assume $\sigma^{(k)}, \alpha^{(k)}$ are fixed for $k=T,1,\dots,K$ and the likelihood is bounded. For either Algorithm~\ref{alg:ESS_ext} or Algorithm~\ref{S-alg:ESS_ext_relu}, let $P$ denote the transition kernel of one full MCMC iteration, $P^t$ the corresponding t-step Markov kernel, and $\Pi_n$ its invariant posterior distribution. There exist constants $0<C<\infty$ and $\rho\in(0,1)$, independent of the initial state, such that
    \[
        \sup_{\bx\in\mathcal X}\|P^t(\bx,\cdot)-\Pi_n\|_{\mathrm{TV}}\le C\rho^t \quad \text{ for } t \in \mathbb{N}.
    \]
\end{theorem}

\begin{algorithm}[!htb]
\caption{Full MCMC algorithm for step function activation model}\label{alg:ESS_ext}
    \begin{algorithmic}[1]
    \Require Target data $\mathcal{D}^{(T)}$, source data $\mathcal{D}^{(1)}, \dots, \mathcal{D}^{(K)}$, sparsity hyperparameter $\bm \lambda$
    \medskip
\State Initialize $\bm\theta^{(k)}=(\bm e^{(k)},\bm v^{(k)})$, $\psi^{(k)}$, $\tau^{(k)}$, $\alpha^{(k)}$ and $\sigma^{(k)}$ for $k=T,1,\dots,K$.
\medskip
\For{$c = 1, \dots, C$} 
    \For{$k = T, 1, \dots, K$} 
        \For{$j=1,\dots,p$}
            \State Update $(v_j^{(k)}, e_j^{(k)})$ from its full conditional posterior via the ESS algorithm.
        \EndFor
        \State Update $\alpha^{(k)}$, $\tau^{(k)}$ and $\psi^{(k)}$ via the ESS algorithm using the Gaussian representations of $\tau^{(k)}$ and $\psi^{(k)}$ given above.
        \State Update $\sigma^{(k)}$ via random-walk Metropolis-Hastings sampler. 
    \EndFor
    \State Repeat $M$ times: Randomly select $\cB \subset  [p]$ and apply a joint MH-update for the collapsed conditional posterior $\Pi_n({\be^{(T)}_\cB}, \bt_\cB \mid {\be^{(T)}_{\cB^c}}, \bt_{\cB^c}, \bm\tau, \bm\alpha, \bm\sigma, \cD_n)$ in \eqref{eq:MH_target}.
    \State Update $\bm \tau \mid  {\be^{(T)}}, \bt^{(1)}, \dots, \bt^{(K)}$ according to \eqref{eq:slice_tau_f} via slice sampling.
    \State With probability $\varepsilon$, apply the renewal step as described in \eqref{eq:renewal_1}--\eqref{eq:renewal_3}.
\EndFor
    \end{algorithmic}
\end{algorithm}

\section{Simulation studies} \label{sec: Simulations}
We report results of simulation studies for several outcome models (linear models, survival regression, quantile regression, and GLMs for binary and count data)
to evaluate the performance of our TL model from Examples \ref{Exa1}--\ref{Exa3} compared to alternative methods. 

\subsection{Comparison of different SSTL slab models}\label{sec: internal_sim} 

\noindent \textbf{Data Generation.} We set the sample sizes to $n_T=100$ and $n_k=200$ for each source. Covariates follow $\bm x^{(k)}_i\iid N_p(\bm 0, \bm \Sigma)$ for all $k=T,1,\dots,K$ and $p=500$,  with the Toeplitz covariance  $\Sigma_{j j'} = 0.7^{|j-j'|}$. Given $\bm x^{(k)}_i$, the outcomes follow a normal linear model with outcome variance  ${\sigma^{(k)}}=1$.

\textbf{Scenarios.} We vary several outcome  parameters: 
(a) The true target vector ${\bm \beta^{(T)}_0}$ has either $s_0 \in \{5,10,20\}$ nonzero entries and each non-zero coefficient is randomly set to  $\pm0.5$.
(b) %
We consider two settings of source data alignment:
{\it Homogeneous source}: the true bias $\bm b_0^{(k)} = \bm 0_p$. 
{\it Heterogeneous source}: we randomly select $60\%$ of the $s_0$ active target coefficients and set the corresponding biases \(b_{0j}^{(k)}=\pm 0.5\). Additionally, select \(3s_0/2\) inactive covariates on average from a common pool of \(4s_0\) inactive covariates and set \(b_{0j}^{(k)}=\pm 1\).
We fix $K=10$ and vary the number of homogeneous sources $K_0$ between $0$--$10$. For each setting we generated $100$ collections of source and target datasets $\cD_n$.

\textbf{Metrics.}
We report the Mean Relative Squared Error (MRSE) defined as $\bbE[\| {\widehat{\bm \beta}^{(T)}} - {\bm \beta^{(T)}_0} \|_2^2 / \| {\bm \beta^{(T)}_0} \|_2^2]$ to evaluate the estimation accuracy of ${\widehat{\bm \beta}^{(T)}} = \bbE[{\bm \beta^{(T)}} \mid \cD_n]$. Variable selection performance is measured by the Brier score $E[\hat f_{B}]$, where $\hat f_{B} = \frac1p \sum_{j=1}^p (\hat{p}_j - o_j)^2$ with  $o_j = \mathcal I ({\beta^{(T)}_{0j}} \neq 0)$ and  $\hat{p}_j = \pi({\beta^{(T)}_j} \neq 0 | \mathcal D_n)$. Lower scores reflect better variable selection accuracy. 

As baseline comparisons, we consider a \textit{Target only} reference model, which uses the same likelihood and prior \eqref{eq:gen_neuro} without incorporating the source datasets, and a \textit{Pooled model} that pools all datasets and applies the \textit{Target only} model. For illustration, we consider the \textit{nlp} slab in these two models.

\begin{figure}[!t]
\centering
\includegraphics[width=\linewidth]{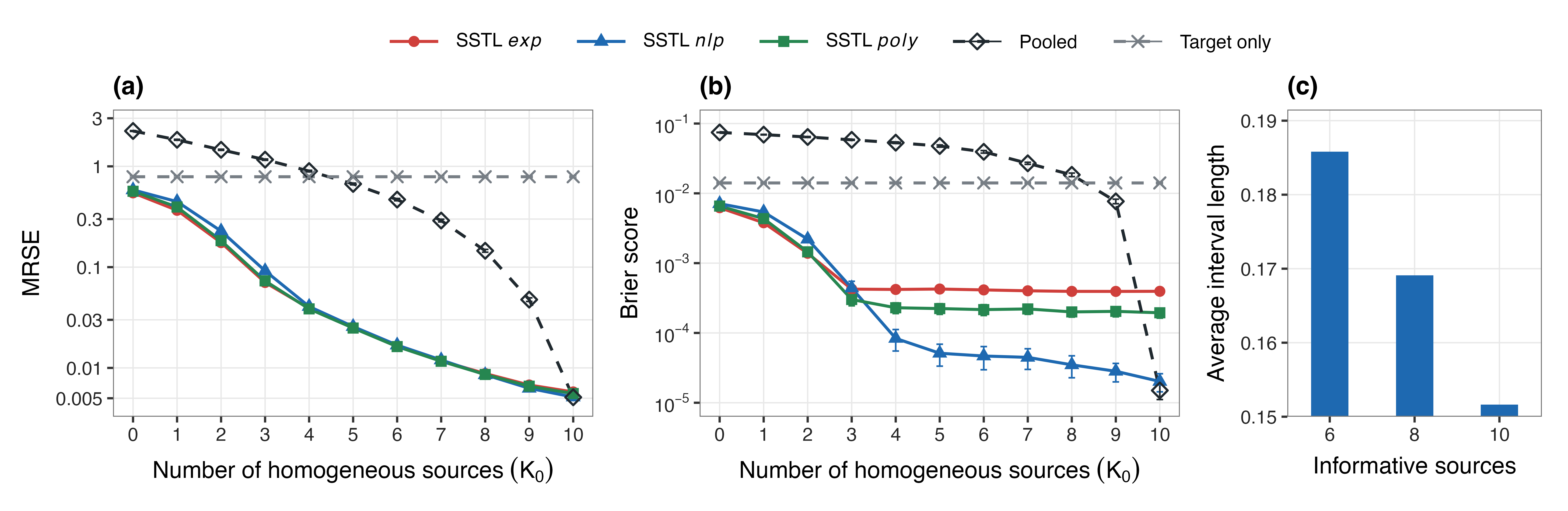}
\caption{Gaussian regression with $p=500$, $s_0=10$ and $K=10$ sources. Panels (a) and (b) show MRSE and Brier scores. Panel (c) shows the mean length of $95\%$ credible intervals for active coefficients under SSTL \textit{nlp}.}
\label{fig: exp1_trans}
\end{figure}

Here we show results for $s_0=10$ (see Supplementary Figure~\ref{S-fig:slab_sparsity} for $s_0=5$ and $20$). Figure \ref{fig: exp1_trans}(a) and (b) show the MRSE and Brier scores respectively as $K_0$ increases from $0$ to $10$. As expected, all three SSTL models exhibit substantial improvement in estimation and variable selection accuracy with  increasing $K_0$. All three slab models yield similar estimation accuracy, while the \textit{nlp} model substantially outperforms the other two in variable selection when $K_0 \geq 4$. When $K_0$ is small, the \textit{pooled} model suffers from negative transfer. In contrast, SSTL outperforms the \textit{target-only} model even when none of the sources are homogeneous, highlighting the robustness to negative transfer via the empirical Bayes source selection procedure (see also Supplementary Figure~\ref{S-fig:eb_comparison}). In the fully homogeneous setting ($K_0=K$), SSTL (\textit{nlp}) achieves approximately the same efficiency as the optimal \textit{pooled} (\textit{nlp}) model. Lastly, Figure~\ref{fig: exp1_trans}(c) shows the average $95\%$ credible interval length for active coefficients under SSTL \textit{nlp} when $K_0=5$. As the effective sample size $\neff_j$ increases, the average interval length decreases, consistent with the theoretical result in Section~\ref{sec: Theory}.

\subsection{Comparison with alternative data analysis} \label{sec: sim comparison}

\subsubsection{Linear Regression}\label{sec: LM}

We consider BLAST \citep{BLAST}, GLMtrans \citep{tian2023transfer}, CONCERT \citep{CONCERT}, and Trans Lasso \citep{li2022transfer} as competitors. Similar to the previous experiments, we specify $p=500$, $s_0=10$, and $K\in\{2,8\}$ with half of the sources heterogeneous.
Otherwise, the data-generating mechanism is identical to Section \ref{sec: internal_sim}. In addition to the previous metrics, we additionally report the average F1 score for variable selection, $\bbE[\widehat{F1}]$, where $\widehat{F1} = \frac{2 |\cS_0 \cap \hat \cS| }{|\cS_0| +|\hat \cS|}$ and $\hat \cS = \{j:  \pi(\beta_j \neq 0 \mid \cD_n) >0.5 \}$, and the average interval score \citep{Gneiting01032007} of the 95\% intervals across all ($\mathrm{Int}_{\mathrm{all}}$) coefficients. The interval score adds a penalty to the interval length that is proportional to the distance between $\beta^{(T)}_{0j}$ and the interval when $\beta^{(T)}_{0j}$ falls outside of it. We provide additional results for (i) non-Gaussian residuals and a higher-dimensional scenario with $p=1000$ in Supplementary Section \ref{S-app: additional sim}.

\textbf{Results.} Table \ref{tab:sim_comparison} summarizes operating characteristics for all TL models. 
SSTL substantially outperforms all competing methods in both estimation and variable selection accuracy. The differences become more pronounced with larger $K$. SSTL also yields the best interval scores, which reflects the covariate-wise efficient uncertainty estimation.

\begin{table}[!tb]
\centering
\caption{Comparison of SSTL with existing TL methods for linear and survival outcomes.}
\label{tab:sim_comparison}
\footnotesize
\setlength{\tabcolsep}{3pt}
\renewcommand{\arraystretch}{0.93}
\resizebox{\textwidth}{!}{%
\begin{tabular}{@{}l c c c c c@{\hspace{1.5em}}l c c c c c@{}}
\toprule
\multicolumn{6}{@{}l}{\textbf{Panel A: Linear regression Model}} &
\multicolumn{6}{l@{}}{\textbf{Panel B: Survival regression Model}} \\
\midrule
Method & $K$ & MRSE & $10^2\times$ Brier & F1 & Int$_{\mathrm{all}}$ & Method & $K$ & MRSE & $10^2\times$ Brier & F1 & Int$_{\mathrm{all}}$ \\
\midrule
SSTL \textit{exp} & 2 & 0.117 & 0.236 & 0.939 & 0.030 & SSTL \textit{exp} & 2 & 0.167 & 0.317 & 0.905 & 0.041 \\
SSTL \textit{nlp} & 2 & \textbf{0.095} & \textbf{0.141} & \textbf{0.954} & \textbf{0.023} & SSTL \textit{nlp} & 2 & \textbf{0.145} & \textbf{0.229} & \textbf{0.918} & \textbf{0.035} \\
SSTL \textit{poly} & 2 & 0.113 & 0.188 & 0.944 & 0.026 & SSTL \textit{poly} & 2 & 0.165 & 0.276 & 0.907 & 0.040 \\
BLAST & 2 & 0.605 & 1.116 & 0.451 & 0.210 & Trans-AFT & 2 & 0.742 & 2.776 & 0.439 & -- \\
GLMtrans & 2 & 0.550 & 5.648 & 0.381 & 0.671 & Transfer Cox & 2 & 0.955 & 4.328 & 0.402 & -- \\
CONCERT & 2 & 0.446 & 0.796 & 0.730 & -- & TransSurv & 2 & 0.573 & 10.570 & 0.366 & -- \\
Trans Lasso & 2 & 0.531 & 7.892 & 0.471 & -- & -- & -- & -- & -- & -- & -- \\
\hdashline
\addlinespace[0.25em]
SSTL \textit{exp} & 8 & 0.013 & 0.082 & 0.982 & 0.008 & SSTL \textit{exp} & 8 & 0.013 & 0.055 & 0.992 & 0.008 \\
SSTL \textit{nlp} & 8 & \textbf{0.011} & \textbf{0.022} & \textbf{0.996} & \textbf{0.005} & SSTL \textit{nlp} & 8 & \textbf{0.010} & \textbf{0.007} & \textbf{1.000} & \textbf{0.005} \\
SSTL \textit{poly} & 8 & 0.013 & 0.057 & 0.986 & 0.007 & SSTL \textit{poly} & 8 & 0.012 & 0.030 & 0.993 & 0.006 \\
BLAST & 8 & 0.441 & 0.770 & 0.594 & 0.150 & Trans-AFT & 8 & 0.591 & 2.250 & 0.566 & -- \\
GLMtrans & 8 & 0.402 & 4.796 & 0.439 & 0.665 & Transfer Cox & 8 & 0.936 & 4.276 & 0.393 & -- \\
CONCERT & 8 & 0.208 & 0.529 & 0.869 & -- & TransSurv & 8 & 0.307 & 15.136 & 0.290 & -- \\
Trans Lasso & 8 & 0.267 & 16.210 & 0.479 & -- & -- & -- & -- & -- & -- & -- \\
\bottomrule
\end{tabular}%
}
\end{table}

\subsubsection{Survival Analysis.}\label{sec: survival}
We consider the AFT model in 
Example (iii) of Section \ref{sec:outcome_model}, with extreme-value residual distribution $f_\epsilon$ and right censoring, i.e. $Y^{(k)}_{i} \in \mathcal C_i=(c^{(k)}_{L,i}, +\infty)$ when $c_{i}^{(k)}=0$. The censoring times $c^{(k)}_{L,i}$ are iid exponentially distributed, %
with mean calibrated so that $30\%$ of the outcomes in each dataset are right-censored. 
Our data generation mechanism is otherwise nearly identical to the previous linear setting, where $p=500$, $s_0=10$, and $K \in \{2, 8\}$ with half of the sources heterogeneous.
We compare SSTL to existing survival TL methods: Trans-AFT \citep{pei2025transaft}, Transfer Cox \citep{li2016transfer}, and TransSurv \citep{qu2026transsurv}. 

Table \ref{tab:sim_comparison}(B) shows that SSTL performs substantially better than its competitors in both estimation and variable selection. 
Both MRSE and Brier score of all three SSTL variants perform at least three times better than that of the closest alternative in every setting. In addition, SSTL is the only model that provides confidence intervals, and yields interval scores comparable to the linear setting even under censoring.

\subsubsection{Binary, Count and Quantile Regression.}

Next, we conduct simulation studies to evaluate SSTL GLM models for binary and count data outcomes, and additionally for quantile estimation. Due to space limitation we report detailed results in Supplemental Sections \ref{S-app: sim logistic}--\ref{S-app: sim quantile}.

For binary outcome data, we specify a logistic GLM via the logit link, $\mathrm{logit} \, {E(Y_i^{(k)} \mid \mu^{(k)}_i)} = \alpha^{(k)} + \bm x_i^{(k)}{'} \bm \beta^{(k)}$. For count outcome data, we specify a Poisson-GLM with a log link, $\log \, {E(Y_i^{(k)} \mid \mu^{(k)}_i)} = \alpha^{(k)} + \bm x_i^{(k)}{'}  \bm \beta^{(k)}$. Lastly, for quantile estimation, we specify $y^{(k)}_i= \alpha^{(k)} + \bm x_i^{(k)}{'} \bm \beta^{(k)} +\varepsilon^{(k)}_i$ with $\varepsilon^{(k)}_i \sim t_3$. All methods seek to estimate $\tau\in\{0.25,0.5,0.75\}$ quantile. The data generation settings are identical to the previous linear and survival scenarios. For the two GLM models, there are no additional dispersion parameters. The results from Tables~\ref{S-tab:sim_logistic}--\ref{S-tab:sim_quantile_varying} give similar conclusions to the previous settings, where SSTL outperforms alternative methods in both estimation and variable selection by a large margin. Compared to alternative methods which provide confidence intervals, SSTL produces shorter intervals at the same or higher level of coverage.

\section{Real Data Applications} \label{sec: Real Data}

\subsection{Predicting survival in ovarian cancer}\label{ovarian-cancer-data}
Ovarian cancer is associated with substantial mortality and exhibits significant heterogeneity in prognosis. Tailoring survival predictions to specific populations is therefore pivotal for personalized treatments, which motivates survival models that transfer information across studies while remaining specific to a target group.

We seek to predict overall survival using demographic and gene expression data for newly diagnosed ovarian cancer patients at a target site leveraging supplemental source data from the \textit{curatedOvarianData} database \citep{ganzfried2013}. The database provides survival, demographic, and transcriptomic data from  $23$ studies containing a total of $2970$ patients. 
To evaluate SSTL, we select nine sufficiently large transcriptomic studies (see Table \ref{tab:rda_metrics_ovarian}) with a total of $1637$ patients and $850$ events.
Observations with negative survival time, missing event status, or incomplete covariate information are removed. We use RNA expression measurements of genes present in all nine datasets as potential predictors. Finally, covariates are standardized separately in each dataset before model fitting. 

We compare SSTL with {\it Lasso-AFT}, a target-only model, and the three survival TL methods from the simulation studies. We fit SSTL \textit{nlp} with an AFT outcome model which is identical to the model from Section~\ref{sec: survival}.
Each of the nine datasets is used as the target study and the remaining as source studies. For each target analysis, following \citep{huang2010variable}, we perform target-specific feature screening by first retaining genes whose first quartile $Q1$ of expression values exceeds the inter-quartile range (i.e., $Q1>IQR$). We then fit separate univariate Cox models for each retained gene and select the $500$ genes with the smallest Wald \(p\)-values. This set is used in the target and source datasets to fit SSTL. 

\begin{table}[!tb]
\centering
\caption{Five-fold cross-validation performance on the nine curatedOvarianData studies (upper rows) and the five TCGA tumor types (lower rows). Standard deviations across validation folds are shown in parentheses.}
\label{tab:rda_metrics_ovarian}\label{tab:rda_metrics_tcga}
\footnotesize
\renewcommand{\arraystretch}{1.03}
\setlength{\tabcolsep}{4.5pt}
\resizebox{\textwidth}{!}{%
\begin{tabular}{lccccccccccc}
\toprule
 & & \multicolumn{2}{c}{Lasso-AFT} & \multicolumn{2}{c}{Trans-AFT} & \multicolumn{2}{c}{Transfer Cox} & \multicolumn{2}{c}{TransSurv} & \multicolumn{2}{c}{SSTL} \\
\cmidrule(lr){3-4} \cmidrule(lr){5-6} \cmidrule(lr){7-8} \cmidrule(lr){9-10} \cmidrule(lr){11-12}
Target Study & \rdaMetric{Samples}{events} & IBS & C-index & IBS & C-index & IBS & C-index & IBS & C-index & IBS & C-index \\
\midrule
\multicolumn{12}{@{}l}{\textit{Ovarian cancer}} \\
GSE14764 & \rdaMetric{78}{21} & \rdaMetric{0.40}{0.20} & \rdaMetric{0.37}{0.11} & \rdaMetric{0.27}{0.08} & \rdaMetric{0.48}{0.14} & \rdaMetric{0.21}{0.07} & \rdaMetric{0.67}{0.16} & \rdaMetric{0.17}{0.05} & \rdaMetric{0.74}{0.21} & \rdaMetricbf{0.14}{0.03} & \rdaMetricbf{0.82}{0.07} \\
GSE18520 & \rdaMetric{53}{41} & \rdaMetric{0.21}{0.07} & \rdaMetric{0.50}{0.00} & \rdaMetric{0.22}{0.07} & \rdaMetric{0.59}{0.16} & \rdaMetric{0.23}{0.10} & \rdaMetric{0.65}{0.13} & \rdaMetric{0.19}{0.05} & \rdaMetric{0.70}{0.07} & \rdaMetricbf{0.18}{0.03} & \rdaMetricbf{0.73}{0.09} \\
GSE26712 & \rdaMetric{185}{129} & \rdaMetric{0.23}{0.05} & \rdaMetric{0.52}{0.03} & \rdaMetric{0.23}{0.05} & \rdaMetric{0.61}{0.10} & \rdaMetric{0.21}{0.05} & \rdaMetric{0.66}{0.06} & \rdaMetric{0.20}{0.04} & \rdaMetric{0.66}{0.05} & \rdaMetricbf{0.17}{0.02} & \rdaMetricbf{0.70}{0.06} \\
GSE30161 & \rdaMetric{58}{36} & \rdaMetric{0.39}{0.19} & \rdaMetric{0.47}{0.05} & \rdaMetric{0.31}{0.09} & \rdaMetric{0.58}{0.16} & \rdaMetric{0.28}{0.12} & \rdaMetricbf{0.76}{0.07} & \rdaMetric{0.24}{0.09} & \rdaMetric{0.71}{0.08} & \rdaMetricbf{0.22}{0.05} & \rdaMetric{0.64}{0.13} \\
GSE32062 & \rdaMetric{179}{82} & \rdaMetric{0.27}{0.09} & \rdaMetric{0.59}{0.08} & \rdaMetric{0.24}{0.10} & \rdaMetric{0.56}{0.09} & \rdaMetric{0.20}{0.09} & \rdaMetric{0.68}{0.04} & \rdaMetric{0.19}{0.09} & \rdaMetric{0.67}{0.04} & \rdaMetricbf{0.16}{0.05} & \rdaMetricbf{0.72}{0.04} \\
GSE49997 & \rdaMetric{194}{57} & \rdaMetric{0.37}{0.07} & \rdaMetric{0.62}{0.08} & \rdaMetric{0.35}{0.03} & \rdaMetric{0.55}{0.08} & \rdaMetric{0.20}{0.04} & \rdaMetricbf{0.74}{0.06} & \rdaMetric{0.17}{0.03} & \rdaMetric{0.68}{0.09} & \rdaMetricbf{0.14}{0.02} & \rdaMetricbf{0.74}{0.06} \\
GSE51088 & \rdaMetric{122}{93} & \rdaMetric{0.24}{0.03} & \rdaMetric{0.55}{0.11} & \rdaMetric{0.25}{0.02} & \rdaMetric{0.54}{0.06} & \rdaMetric{0.20}{0.03} & \rdaMetricbf{0.70}{0.04} & \rdaMetric{0.19}{0.04} & \rdaMetric{0.69}{0.06} & \rdaMetricbf{0.17}{0.02} & \rdaMetricbf{0.70}{0.06} \\
GSE9891 & \rdaMetric{258}{113} & \rdaMetric{0.23}{0.05} & \rdaMetric{0.53}{0.04} & \rdaMetric{0.23}{0.04} & \rdaMetric{0.50}{0.00} & \rdaMetric{0.19}{0.04} & \rdaMetric{0.70}{0.05} & \rdaMetric{0.19}{0.03} & \rdaMetric{0.72}{0.04} & \rdaMetricbf{0.16}{0.02} & \rdaMetricbf{0.75}{0.06} \\
TCGA & \rdaMetric{510}{278} & \rdaMetric{0.18}{0.03} & \rdaMetric{0.50}{0.00} & \rdaMetric{0.18}{0.03} & \rdaMetric{0.59}{0.07} & \rdaMetric{0.15}{0.03} & \rdaMetric{0.66}{0.03} & \rdaMetric{0.15}{0.02} & \rdaMetric{0.65}{0.04} & \rdaMetricbf{0.14}{0.02} & \rdaMetricbf{0.69}{0.04} \\
\midrule[\heavyrulewidth]
\multicolumn{12}{@{}l}{\textit{TCGA pan-cancer}} \\
BLCA & \rdaMetric{125}{48} & \rdaMetric{0.32}{0.11} & \rdaMetric{0.56}{0.09} & \rdaMetric{0.30}{0.12} & \rdaMetric{0.50}{0.02} & \rdaMetric{0.21}{0.05} & \rdaMetric{0.75}{0.08} & \rdaMetric{0.21}{0.09} & \rdaMetric{0.73}{0.12} & \rdaMetricbf{0.16}{0.03} & \rdaMetricbf{0.77}{0.10} \\
HNSC & \rdaMetric{159}{69} & \rdaMetric{0.28}{0.09} & \rdaMetric{0.56}{0.07} & \rdaMetric{0.28}{0.10} & \rdaMetric{0.61}{0.12} & \rdaMetric{0.24}{0.13} & \rdaMetric{0.67}{0.04} & \rdaMetricbf{0.21}{0.05} & \rdaMetric{0.68}{0.06} & \rdaMetricbf{0.21}{0.03} & \rdaMetricbf{0.71}{0.10} \\
KIRC & \rdaMetric{415}{141} & \rdaMetric{0.31}{0.06} & \rdaMetric{0.51}{0.02} & \rdaMetric{0.31}{0.06} & \rdaMetric{0.54}{0.09} & \rdaMetric{0.17}{0.03} & \rdaMetric{0.68}{0.04} & \rdaMetric{0.17}{0.03} & \rdaMetric{0.68}{0.07} & \rdaMetricbf{0.16}{0.02} & \rdaMetricbf{0.70}{0.04} \\
LUAD & \rdaMetric{203}{62} & \rdaMetric{0.24}{0.13} & \rdaMetric{0.56}{0.08} & \rdaMetric{0.23}{0.13} & \rdaMetric{0.63}{0.07} & \rdaMetricbf{0.18}{0.05} & \rdaMetric{0.73}{0.09} & \rdaMetric{0.21}{0.08} & \rdaMetric{0.71}{0.07} & \rdaMetric{0.19}{0.06} & \rdaMetricbf{0.74}{0.05} \\
THCA & \rdaMetric{396}{14} & \rdaMetric{0.43}{0.33} & \rdaMetric{0.56}{0.06} & \rdaMetric{0.31}{0.12} & \rdaMetric{0.57}{0.23} & \rdaMetricbf{0.09}{0.02} & \rdaMetric{0.82}{0.16} & \rdaMetricbf{0.09}{0.02} & \rdaMetric{0.68}{0.19} & \rdaMetricbf{0.09}{0.03} & \rdaMetricbf{0.87}{0.11} \\
\bottomrule
\end{tabular}
}

\vspace{0.3em}
\begin{minipage}{\textwidth}
\textit{TCGA abbreviations:} BLCA, bladder urothelial carcinoma; HNSC, head and neck squamous cell carcinoma; KIRC, kidney renal clear cell carcinoma; LUAD, lung adenocarcinoma; THCA, thyroid carcinoma.
\end{minipage}
\end{table}%

We consider the integrated Brier score (IBS) and the cross-validated C-index \cite{harrell1982evaluating} for each data-analysis approach.  
The C-index is the proportion of   pairs of observations whose predicted and observed survival orderings agree; values of $1$ and $0.5$ indicate perfect and at-random discrimination. 
IBS is the time-averaged squared error between predicted survival probabilities and observed survival status, inversely weighted by the  censoring probability. Lower IBS values indicate better predictive accuracy.

For each target-dataset, we use 5-fold cross validation (CV) to evaluate the TL model performance, splitting the target data into training and validation sets, while keeping the full source datasets across CV splits. Table \ref{tab:rda_metrics_ovarian} shows the full results. In most target datasets, the TL models outperform the target-only Lasso-AFT model, indicating that at least some sources are informative towards prediction in the target study. Across the nine target studies, SSTL achieves the lowest IBS in every analysis and the highest C-index in eight. We also observe negative transfer in GSE51088 for Trans-AFT and GSE18520 for Transfer Cox, which could suggest that some sources are uninformative in these target analyses. Whereas SSTL remains robust and achieves improved C-index and IBS on both studies.

\subsection{Pan-cancer transfer learning using the TCGA database}\label{TCGA-Data}

Cancer treatment development increasingly focuses on therapeutics that target biological mechanisms shared across multiple cancer types. Accordingly, clinical investigations have shifted toward biomarker-driven approaches that match therapies to cancer types most likely to benefit from a given treatment \citep{conley2014molecular}. The pan-cancer analysis pioneered by The Cancer Genome Atlas (TCGA) program integrates data across multiple tumor types and sites to improve our understanding of tumor evolution 
\citep{weinstein2013cancer}. TCGA provides transcriptomic measurements and survival outcomes for a broad range of cancers. We consider a pan-cancer setting in which different TCGA tumor types that are biologically related to a target cancer are leveraged to improve survival prediction beyond single tumor type predictions. However, direct pooling of these datasets may be inappropriate because of heterogeneity in tumor-specific characteristics,  patient populations, and censoring patterns. We therefore applied SSTL to pan-cancer analysis of TCGA datasets.

We selected $5$ datasets from the TCGA database of various cancer types (see Table~\ref{tab:rda_metrics_tcga}) with available survival times,  event indicators and transcriptomic data, resulting in a total of $1,298$ patients and $334$ events. 
Our data pre-processing steps and the alternative survival analysis methods we considered are identical to Section \ref{ovarian-cancer-data}. 
Table~\ref{tab:rda_metrics_tcga} shows, for each survival data analysis approach, the cross-validated IBS and C-index scores for each of the five target tumor types (target TCGA datasets). 
SSTL attains the highest C-index in all target studies and the lowest IBS-score in four of the five tumor types.

\section{Discussion} \label{sec: Discussion}
We propose SSTL, a likelihood-agnostic Bayesian transfer learning framework for general high-dimensional regression models. Using a latent Gaussian representation, we construct flexible DSS priors with heavy-tailed slab densities and develop an efficient MCMC sampler for a broad range of outcome distributions. Theoretically, we show that under potentially censored outcomes, SSTL simultaneously improves upon single-study methods in estimation, variable selection, and uncertainty quantification within a unified framework while remaining robust to cross-study heterogeneity. 
On synthetic and real datasets, SSTL shows better prediction and more precise interval estimation than state-of-the-art TL models.   

Although we focus on high-dimensional regression models, the proposed TL prior and its latent Gaussian representation do not rely on the linear predictor structure and can be extended to other statistical methods, such as graphical models. Another promising direction is extending SSTL to federated learning and privacy-preserving settings, particularly when privacy constraints prevent the sharing of individual-level source data. Other directions of future work include hierarchical Bayesian modeling as an alternative to our Empirical Bayesian source-study inclusion algorithm, which can properly quantify a posterior distribution over similarities between source and target studies.

\section*{\large Data availability statement}
The curatedOvarianCancer and TCGA database are available from \href{https://www.bioconductor.org/packages/release/data/experiment/html/curatedOvarianData.html}{BioConductor} and \href{https://www.cbioportal.org}{cBioPortal}. Code to reproduce all analyses is available at \href{https://github.com/andyljk/SSTL}{https://github.com/andyljk/SSTL}.

\section*{\large Acknowledgments}
We are grateful to OpenAI’s GPT-5.6 and GPT-6 for assistance in exploring possible proof strategies for Theorem~\ref{thrm: Consistency}, and for refining the R package. The authors retain full responsibility for all content.

\setlength{\bibsep}{0pt}

\clearpage
\setcounter{section}{0}
\renewcommand{\thesection}{S\arabic{section}}
\providecommand{\theHsection}{}
\renewcommand{\theHsection}{supp.\arabic{section}}
\setcounter{equation}{0}
\renewcommand{\theequation}{S\arabic{equation}}
\providecommand{\theHequation}{}
\renewcommand{\theHequation}{supp.\arabic{equation}}
\setcounter{figure}{0}
\renewcommand{\thefigure}{S\arabic{figure}}
\providecommand{\theHfigure}{}
\renewcommand{\theHfigure}{supp.\arabic{figure}}
\setcounter{table}{0}
\renewcommand{\thetable}{S\arabic{table}}
\providecommand{\theHtable}{}
\renewcommand{\theHtable}{supp.\arabic{table}}
\setcounter{algorithm}{0}
\renewcommand{\thealgorithm}{S\arabic{algorithm}}
\providecommand{\theHalgorithm}{}
\renewcommand{\theHalgorithm}{supp.\arabic{algorithm}}
\setcounter{lemma}{0}
\renewcommand{\thelemma}{S\arabic{lemma}}
\providecommand{\theHlemma}{}
\renewcommand{\theHlemma}{supp.\arabic{lemma}}
\setcounter{theorem}{0}
\renewcommand{\thetheorem}{S\arabic{theorem}}
\providecommand{\theHtheorem}{}
\renewcommand{\theHtheorem}{supp.\arabic{theorem}}
\setcounter{assumption}{0}
\renewcommand{\theassumption}{S\arabic{assumption}}
\providecommand{\theHassumption}{}
\renewcommand{\theHassumption}{supp.\arabic{assumption}}
\pdfbookmark[1]{Supplementary Material}{supplement}
\begin{center}
\begin{singlespace}
\LARGE Supplementary Material for ``Robust Transfer Learning in Likelihood Agnostic Bayesian Regression Models''\par
\end{singlespace}
\end{center}
\section{Details of Posterior Sampling}

\subsection{Algorithm for sampling ReLU Spike Models} \label{S-sec:MCMC_relu}

In this section, we illustrate the posterior sampling algorithm for ReLU activation models from Examples \ref{Exa1} and \ref{Exa2}. The key structural difference from the indicator activation models is that the ReLU spike component $H_\psi(v)$ controls both discrete inclusion and coefficient magnitude. This results in no available closed form of the $\be$ and $\bt$, and we can no longer sample $(\bm v, \bm\psi)$ conditional on fixed $\be, \bt$. To address this, we introduced modified steps after applying the ESS-within-Gibbs update same as the model.

\noindent \textbf{Conditional marginal joint update.} The joint sampling step \eqref{eq:MH_target} by additionally conditioning on $\bm\psi, \bm\tau, |\bm e_\cB|$. The conditional slab distribution is then given by $\tilde{\pi}^{(k)}_A(t) = \frac{1}{2W_{\tau^{(k)}}(|e_j^{(k)}|)}\phi(\psi^{(k)} + \frac{|t|}{W_{\tau^{(k)}}(|e_j^{(k)}|)})$ for each $k=T,1,\dots,K$. The full conditional posterior is then given by

\begin{equation} \label{S-eq:MH_target_relu}
    \begin{aligned}
        &\quad\Pi_n(\be_\cB, \bt_\cB \mid \be_{\cB^c}, \bt_{\cB^c}, \bm\psi, \bm\tau, |\bm e_\cB|, \bm\alpha, \bm\sigma, \cD_n) \\
        &\propto L(\be,\bt) \Phi(\psi^{(T)})^{|\cB \setminus \cS^{(T)}|} \prod_{j \in \cS^{(T)} \cap \cB} \tilde{\pi}^{(T)}_A(\beta_j) \prod_{k=1}^K \left\{ \Phi(\psi^{(k)})^{|\cB \setminus \cS^{(k)}|} \prod_{j \in \cS^{(k)}\cap \cB} \tilde{\pi}^{(k)}_A(b_j^{(k)}) \right\}.
    \end{aligned}
\end{equation}
As in Section~\ref{sec: Posterior Inference}, we propose $(\be_{\cB}', \bt_{\cB}') \sim q(\cdot)$ from the factorized working Gaussian approximation (Section~\ref{S-sec:MH_proposal}) and apply the standard Metropolis–Hastings acceptance criterion. An accepted draw is lifted back to the latent space with $\bm\psi, \bm\tau, |\bm e_\cB|$ held fixed. For $j \in \cS'^{(T)} \cap \cB$, set $e_j^{(T)} = \sign(\beta_j')|e_j^{(T)}|$ and $v_j^{(T)} = \psi^{(T)} + |\beta_j'|/(\tau^{(T)} W_1(|e_j^{(T)}|))$, for $j \in \cB \setminus \cS'^{(k)}$, assign a random sign $e_j^{(k)} = \pm |e_j^{(k)}|$ and draw $v_j^{(k)} \sim N(0,1) \mid v_j^{(k)} \le \psi^{(k)}$. The analogous procedure is performed for each $\bt^{(k)}$.

\noindent \textbf{Expanded Interweaving updates.} In the ReLU activation models, $|e_j^{(k)}|, \tau^{(k)}, \psi^{(k)}$ are jointly coupled. We thus generalize \eqref{eq:slice_tau_f} by updating all three quantities while holding the marginal coefficients $\be, \bt$ and support $\cS^{(k)}$ fixed. The likelihood is invariant similar to \eqref{eq:slice_tau_f} and the exact full conditionals are given by

\begin{equation} \label{S-eq:slice_e_f_relu}
    \begin{aligned}
        &\pi(|e_j^{(T)}| \mid \beta_j, \tau^{(T)}, \psi^{(T)}) \\
        &\quad\propto \frac{1}{W_{\tau^{(T)}}(|e_j^{(T)}|)}\exp \left(-\frac{|e_j^{(T)}|^2}{2} - \frac{1}{2}(\psi^{(T)} + \frac{|\beta_j|}{\tau^{(T)} W_1(|e_j^{(T)}|)})^2 \right),
        \quad j \in \cS^{(T)}, 
    \end{aligned}
\end{equation}
\begin{equation} \label{S-eq:slice_tau_f_relu}
    \begin{aligned}
        &\pi(\tau^{(T)} \mid \be, \cS^{(T)}, |\bm e^{(T)}|, \psi^{(T)}) \\
        &\quad\propto \pi_\tau(\tau^{(T)})\,(\tau^{(T)})^{-|\cS^{(T)}|}\exp \left(-\frac{\psi^{(T)}}{\tau^{(T)}}\sum_{j \in \cS^{(T)}} \frac{|\beta_j|}{W_1(|e_j^{(T)}|)}- \frac{1}{2(\tau^{(T)})^2}\sum_{j \in \cS^{(T)}} \frac{\beta_j^2}{W_1(|e_j^{(T)}|)^2} \right), 
    \end{aligned}
\end{equation}
\begin{equation} \label{S-eq:slice_psi_f_relu}
    \begin{aligned}
        &\log \pi(\psi^{(T)} \mid \be, \cS^{(T)}, |\bm e^{(T)}|, \tau^{(T)}) \\
        &\quad= -\frac{|\cS^{(T)}| + 1}{2}(\psi^{(T)})^2 - \psi^{(T)}\sum_{j \in \cS^{(T)}} \frac{|\beta_j|}{\tau^{(T)} W_1(|e_j^{(T)}|)} + \big(\lambda^{(T)} + p - |\cS^{(T)}| - 1\big)\log \Phi(\psi^{(T)}),
    \end{aligned}
\end{equation}
and analogously for each source study with $\bt^{(k)}$. Using these densities, we update $|e_j^{k}|$ via Metropolis-Hastings if $j \in \cS^{(k)}$ and sample $e_j^{(k)} \sim N(0,1)$ otherwise, and update $\tau^{(k)}$ and $\psi^{(k)}$ via slice sampling. Afterwards, we reconstruct the latent state by setting $e_j^{(T)} = \sign(\beta)|e_j^{(T)}|$ and $v_j^{(T)} = \psi^{(T)} + |\beta_j|/W_{\tau^{(T)}}(|e_j^{(T)}|)$ for $j \in \cS^{(T)}$ (and analogously for $b_j^{(k)}$), and reset $v_j^{(k)} \sim N(0,1) \mid v_j^{(k)} \le \psi^{(k)}$ if $j \notin \cS^{(k)}$.

\noindent \textbf{Renewal step.} In the ReLU activation models, $\bm v, \bm\psi$ cannot be straightforwardly sampled fixing $\be, \bt$. We introduce an augmented parameterization to circumvent this problem. The priors conditional on $\cS^{(k)}$ are given by $1 - \Phi(\psi^{(k)}) \sim \mathrm{Beta}(1 + |\cS^{(k)}|,\, \lambda^{(k)} + p - |\cS^{(k)}|)$ and $v_j^{(k)}$ are truncated standard normals above or below $\psi^{(k)}$. We define the following 

\begin{align}
U_\psi^{(k)} &= F_B^{(k)}\big(1 - \Phi(\psi^{(k)})\big) \label{S-eq:relu_pit_psi} \\
U_j^{(k)} &= \begin{cases} \dfrac{\Phi(v_j^{(k)}) - \Phi(\psi^{(k)})}{1 - \Phi(\psi^{(k)})}, & j \in \cS^{(k)}, \\ \dfrac{\Phi(v_j^{(k)})}{\Phi(\psi^{(k)})}, & j \notin \cS^{(k)}, \end{cases} \label{S-eq:relu_pit_v}
\end{align}
where $F_B^{(k)}$ is the distribution function of $\mathrm{Beta}(1 + |\cS^{(k)}|,\, \lambda^{(k)} + p - |\cS^{(k)}|)$. Let $\cS_{\rm all}=(\cS^{(T)},\cS^{(1)},\ldots,\cS^{(K)})$, denote the collection of variables in \eqref{S-eq:relu_pit_psi}--\eqref{S-eq:relu_pit_v} by $\bm U$ and the inverse transformation by $(\bm v,\bm\psi)=D(\bm U;\cS_{\rm all})$. We introduce auxiliary variables $(\tilde{\bm v},\tilde{\bm\psi})$ with the same prior distribution as $(\bm v,\bm\psi)$ and denote $\tilde{\cS}_{\rm all}=(\tilde{\cS}^{(T)},\ldots,\tilde{\cS}^{(K)})$, where $\tilde{\cS}^{(k)}=\{j\in[p]:\tilde v_j^{(k)}>\tilde\psi^{(k)}\}$. Let $\tilde\Pi_n$ denote the augmented posterior with likelihood evaluated at $(D(\bm U;\tilde{\cS}_{\rm all}),\bm e,\bm\tau)$, conditional on $\bm\alpha,\bm\sigma$. The renewal step is given by
\begin{align} 
    (\tilde{\bm v}^{(k)}, \tilde{\psi}^{(k)}) &\sim \pi(\tilde{\bm v}^{(k)}, \tilde{\psi}^{(k)} \mid \tilde{\cS}^{(k)} = \cS^{(k)}) \quad \text{for each } k = T, 1, \dots, K, \label{S-eq:renewal_1_relu} \\ 
    \tilde{\bm\psi} &\sim \tilde\Pi_n(\cdot \mid \tilde{\bm v}, \bm U, \bm e, \bm\tau, \bm\alpha, \bm\sigma, \cD_n), \label{S-eq:renewal_2_relu} \\ 
    (\bm v,\bm\psi,\bm e,\bm\tau) &\sim \Pi(\cdot\mid\cS_{\rm all}=\varnothing) \quad\text{if }\tilde{\cS}_{\rm all}=\varnothing,\quad\text{else set }(\bm v,\bm\psi)=D(\bm U;\tilde{\cS}_{\rm all}). \label{S-eq:renewal_3_relu}
\end{align}

Since $\tilde{\cS}_{\rm all}=\cS_{\rm all}$ in \eqref{S-eq:renewal_1_relu}, the initial auxiliary draw leaves $(\bm v,\bm\psi)$ unchanged. In \eqref{S-eq:renewal_2_relu}, we perform one ESS update from the indicated conditional distribution. We hold $\bm U$ and $\tilde{\bm v}$ fixed and, for each proposed $\tilde{\bm\psi}$, recompute $\tilde{\cS}_{\rm all}$ and evaluate the likelihood using $(\bm v,\bm\psi)=D(\bm U;\tilde{\cS}_{\rm all})$. In \eqref{S-eq:renewal_3_relu}, we use the support $\tilde{\cS}_{\rm all}$ after the ESS update. The full sampling procedure is provided in Algorithm~\ref{S-alg:ESS_ext_relu}.

\begin{algorithm}[!htb]
\caption{Full MCMC algorithm for ReLU activation model}\label{S-alg:ESS_ext_relu}
    \begin{algorithmic}[1]
    \Require Target data $\cD^{(T)}$, source data $\cD^{(1)}, \dots, \cD^{(K)}$, partitions for the target and each source vector $\cA^{(T)}, \cA^{(1)}, \ldots, \cA^{(K)}$, sparsity hyperparameter $\bm \lambda$
    \medskip
\State Initialize $\bm\theta^{(k)}=(\bm e^{(k)},\bm v^{(k)})$, $\psi^{(k)}$, $\tau^{(k)}$, $\alpha^{(k)}$ and $\sigma^{(k)}$ for $k=T,1,\dots,K$.
\medskip
\For{$c = 1, \dots, C$} 
    \For{$k = T, 1, \dots, K$} 
        \For{$A^{(k)}_\ell \in \cA^{(k)}$}
            \State Update $\bm \theta_{\cA^{(k)}_\ell}^{(k)}$ given $\bm \theta_{\cA^{(k)}_{-\ell}}^{(k)}, \bm \theta_{\cA^{(k)}_{+\ell}}^{(k)}, \bm \theta^{(T)}$ and $\bm \theta^{(k')}, k'\neq k$ via the ESS algorithm.
        \EndFor
        \State Update $\alpha^{(k)}$, $\tau^{(k)}$ and $\psi^{(k)}$ via the ESS algorithm using the Gaussian representations of $\tau^{(k)}$ and $\psi^{(k)}$ in Section~\ref{sec: Posterior Inference}.
        \State Update $\sigma^{(k)}$ via random-walk Metropolis-Hastings sampler. 
    \EndFor
    \State Repeat $M$ times: Randomly select a set $\cB \in [p]$ and apply a joint MH update to the collapsed conditional posterior $\Pi_n(\be_\cB, \bt_\cB \mid \be_{\cB^c}, \bt_{\cB^c}, \bm\psi, \bm\tau, |\bm e_\cB|, \bm\alpha, \bm\sigma, \cD_n)$ following \eqref{S-eq:MH_target_relu}.
    \State Update $\bm\tau, \bm\psi$, and each $|e_j^{(k)}|$ conditional on $\be, \bt$ fixed, following \eqref{S-eq:slice_e_f_relu}--\eqref{S-eq:slice_psi_f_relu}.
    \State With probability $\varepsilon$, apply the renewal step as described in \eqref{S-eq:renewal_1_relu}--\eqref{S-eq:renewal_3_relu}.
\EndFor
    \end{algorithmic}
\end{algorithm}

\subsection{Constructing the proposal distribution of joint MH update of \texorpdfstring{$\be$ and $\bt$}{beta and b}} \label{S-sec:MH_proposal}

Let $\bx=[\be_\cB^{(T)}{'}, \bt_\cB^{(1)}{'}, \dots, \bt_\cB^{(K)}{'}]'$ be the block of parameters to sample. To construct an efficient proposal distribution, we approximate the true conditional posterior of $\bx$ using a Gaussian mixture of the densities $q(\bx) = q(\be_{\cA_T})\otimes \bm\delta_{0,\cA_T^c} \prod_{k=1}^Kq(\bt^{(k)}_{\cA_k})\otimes \bm\delta_{0,\cA_k^c}$, where $\cA_k \subseteq\cB$ for each $k=T,1,\dots,K$. We formulate a working Bayesian model using a quadratically approximated data likelihood and a working Gaussian prior on $\bx$. The working prior and approximate log likelihood are given by
\begin{equation} \label{S-eq:MH_proposal_approx}
    \bx \sim N(\bm 0, \bm\Sigma), \quad
    \ell_{\mathcal B}(\bm x) \approx C+\bm h'\bm x-\frac12\bm x'\bm Q\bm x.
\end{equation}
Initialized at \(\bx_0=0\), a fixed number of Newton-Raphson updates are performed,
\[
\bm h_t=\nabla\ell_{\mathcal B}(\bm x_t)+\bm Q_t\bm x_t, \quad
\bm x_{t+1}=(\bm Q_t+\bm\Sigma^{-1})^{-1}\bm h_t,
\]
where \(\bm Q_t\) is the negative Hessian \footnote{When the negative Hessian is ill-conditioned, it is replaced by a positive semi-definite approximation.}. In numerical simulations, we found that setting $\bm\Sigma = \diag(\bm\Sigma_T,\bm\Sigma_1,\dots,\bm\Sigma_K)$ where $\bm\Sigma_k = (\tau^{(k)})^2 \bm I$ gives good efficiency. Now, \eqref{S-eq:MH_proposal_approx} yields a conjugate Gaussian Bayesian model for $\bx$, which gives closed form densities for the marginal distribution of $\be_\cB$ and conditional distributions $\bt^{(k)}_\cB$. The approximation is given by
\[
q(\be_\cB^{(T)},\bt_\cB) = q_T(\bm\beta_{\mathcal B}^{(T)}) \prod_{k=1}^K
q_k(\bm b_{\mathcal B}^{(k)}\mid\bm\beta_{\mathcal B}^{(T)}) = N(\bm\mu_T, \bm P_T^{-1})\prod_{k=1}^K N(\bm\mu_k, \bm P_k^{-1}),
\]
where $\bm P_T =\bm Q_{TT}+\bm\Sigma_T^{-1} - \sum_{k=1}^K \bm Q_{Tk}(\bm Q_{kk}+\bm\Sigma_k^{-1})^{-1}\bm Q_{kT}$, $ \bar{\bm h}_T =\bm h_T-\sum_{k=1}^K \bm Q_{Tk}(\bm Q_{kk}+\bm\Sigma_k^{-1})^{-1}\bm h_k$ and $\bm P_k=\bm Q_{kk}+\bm\Sigma_k^{-1}$, $\bar{\bm h}_k = \bm h_k-\bm Q_{kT}\be_\cB^{(T)}$.

To complete the proposal, we calculate working posterior weights for all possible $\cA \subseteq \cB$. Again, Gaussian conjugacy admits a closed-form marginalization for the unnormalized weights
\[
w_k(\cA) \propto \pi_k(\cA)\,
|\bm\Sigma_{k,\mathcal A\mathcal A}|^{-1/2}
|\bm P_{k,\cA\cA}|^{-1/2}
\exp\left\{
\frac12\bar{\bm h}_{k,\cA}'
\bm P_{k,\cA\cA}^{-1}
\bar{\bm h}_{k,\cA}
\right\},
\]
where $\pi_k(\cA)$ is the prior density under the model specified in \eqref{eq:gen_DSS}. In numerical experiments, we found that replacing the Gaussian proposal with a mixture of Gaussian and $t_3$-distribution improves the overall proposal efficiency by allowing heavier-tailed proposals and thus our implementation adopts this.

\subsection{Empirical Bayes hyperparameter estimation} \label{S-sec: SAEM EB}
\begin{figure}[t!]
    \centering
    \includegraphics[width=\linewidth]{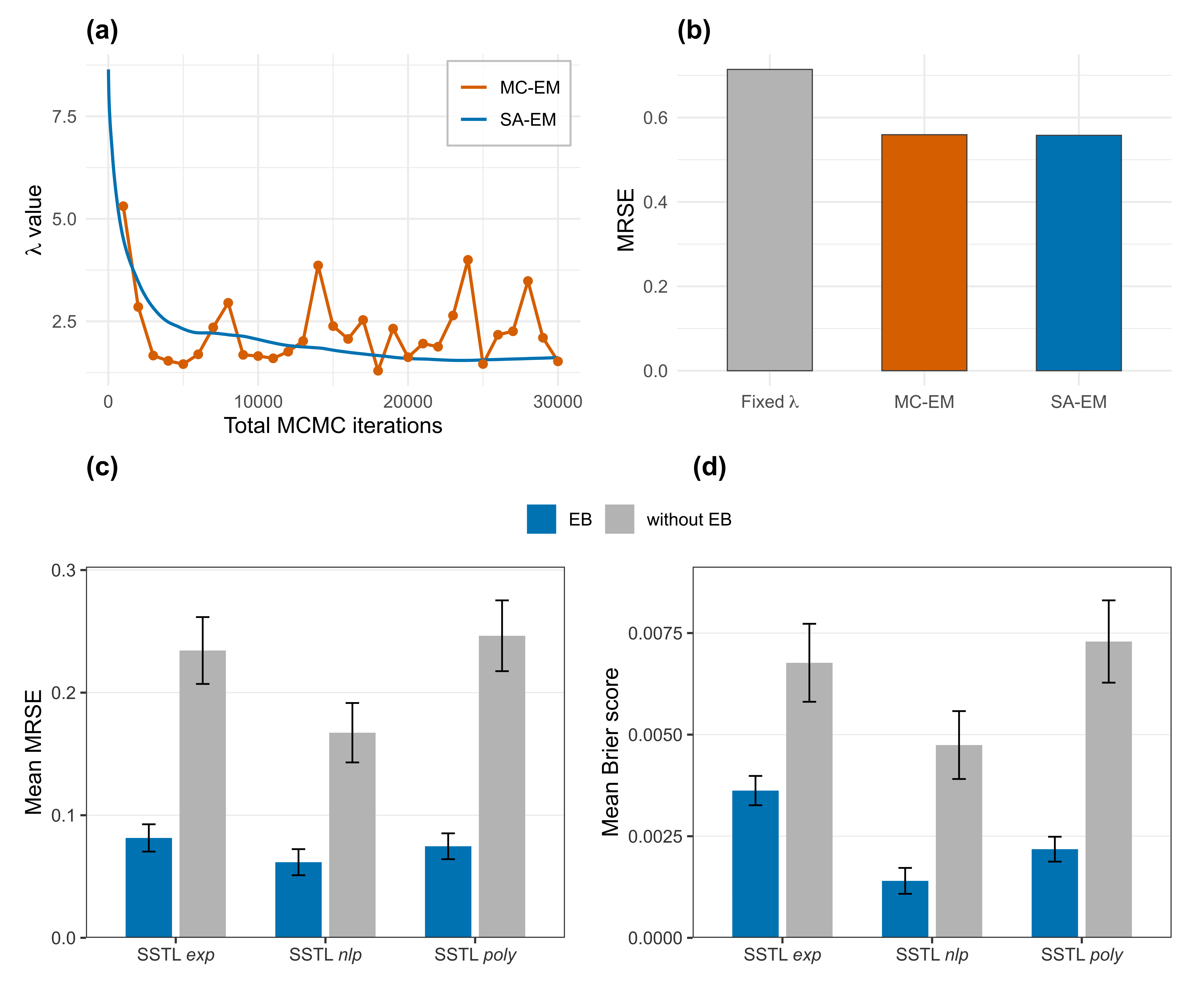}
    \caption{Comparison of SSTL with and without empirical Bayes source study selection. 
    Panel (a) shows optimization trajectories of MC-EM and the proposed SA-EM algorithm for a simulated dataset ($K=4, s_0=20, p=200$ and \textit{exp} slab).
    Panel (b) shows for the same dataset, the 
    MRSE $=\bbE[\| \widehat{\be} - \be_0 \|_2^2 / \| \be_0 \|_2^2]$ of the point estimator $\widehat{\be} = \bbE[\be \mid \cD_n]$ using either a fixed $\bm \lambda$, MC-EM or SA-EM to estimate $\bm \lambda$.
    Panels (c) and (d) show the average MRSE and the average Brier score for $\be$ across $100$ simulations of $K=4$ datasets.    
    }
    \label{S-fig:eb_comparison}    
\end{figure}

We describe the implementation of the  empirical Bayes estimates  \eqref{eq:emp:Bay} of the sparsity parameters $\bm \lambda$ that 
govern source data selection and information transfer outlined in Section \ref{sec: Source selection}. 
Our algorithm is motivated by the empirical Bayes procedure based on an augmented MCMC sampler in \cite{supp-casella2001empirical}. 
We use an EM algorithm, treating $\bm \psi$ as latent variables, to obtain the maximum likelihood estimate $\hat{\bm \lambda} = \argmax p_\lambda (\cD_n)$ by cycling at each iteration $t=1,2, \ldots$ of the algorithm through the usual E-step $Q(\bm \lambda \mid \bm \lambda_t) = E_{\pi_{\bm \lambda_t}(\bm \psi \mid \cD_n)} [\log p_{\bm \lambda}(\cD_n, \bm \psi)]$ followed by the M-step $\bm \lambda_{t+1} = \argmax_{\bm \lambda} Q(\bm \lambda \mid \bm \lambda_t)$. Since the expectation $Q(\bm \lambda \mid \bm \lambda_t)$ is not available in closed form, we use our Gibbs sampler to approximate the expectation in the {\it E-step} using a Monte Carlo estimator of $Q(\bm \lambda | \bm \lambda_t)$.
Specifically, the MC-EM algorithm starts with an initial guess $\bm \lambda_0$, and then repeats the following steps until convergence:
\begin{enumerate}
    \item Draw $M$ samples $\bm \psi_{1}, \ldots, \bm \psi_{M}$ from $\pi(\bm \psi | \cD_n, \bm \lambda_t)$ using Algorithm \ref{alg:ESS_ext} or \ref{S-alg:ESS_ext_relu}.
    \item MC-E step: Define $Q(\bm \lambda| \bm \lambda_{t}) = \frac{1}{M}\sum_{m=1}^M \log p_{\bm \lambda}(\bm \psi_m, \cD_n)$
    \item M Step: set $\lambda^{(k)}_{t+1} = \underset{\lambda^{(k)}>0}{\argmax} \: Q(\bm \lambda | \bm \lambda_{t}) = -M/\sum_{m=1}^M \log \Phi(\psi_m ^{(k)})$ for $k=T, 1, \ldots, K$.
\end{enumerate}
In our empirical evaluations we observe that a reliable performance of the above MC-EM algorithm requires a large number of samples $M$, as the Monte Carlo approximation error of the Q-function dominates the M-step. This can lead to convergence issues and oscillations of the updated parameters $\bm \lambda_t$ around the optimum $\hat {\bm \lambda}$. Figure \ref{S-fig:eb_comparison}(a) visualizes this phenomenon, for a small {\it in silico} dataset with $n_T=150$ observations and $p=200$ potential predictors of survival, in which $s_0=20$ have a non-null effect on the outcome. 
To overcome this issue, we adapt a scheduled stochastic approximation EM (SA-EM) algorithm \citep{supp-delyon1999saem}, which reduces the computational burden (i.e., large $M$) and has, according to our evaluations, better convergence behavior. The procedure is described in Algorithm \ref{S-alg:SAEM}.

\begin{algorithm}
    \caption{Stochastic Approximation EM algorithm for EB estimation}\label{S-alg:SAEM}
    \begin{algorithmic}[1]
        \Require Initial values for $\bm{\lambda}_0$, $\bm{\theta}_0$, $\bm \delta_0$, set iteration index $t=1$.
        \Require Hyperparameters $\gamma \in (0.5,1], \quad \alpha_{lr} \in (0,1], \quad \phi>0$.
        \medskip
        \While{not converged}
            \State Draw $M$ posterior samples conditional on $\bm{\lambda}_{t-1}$ via Algorithm \ref{alg:ESS_ext} or \ref{S-alg:ESS_ext_relu}
            \For{$k = T, 1, \dots, K$} 
               \State Set $\delta^{(k)}_{t} = (1-t^{-\gamma}) \delta^{(k)}_{t-1} + t^{-\gamma}\frac{1}{M}\sum_{m=1}^M \log \Phi(\psi^{(k)}_m)$
               \State Set $\bar{\lambda}^{(k)} = -1/\delta^{(k)}_{t}$, 
               \State Set $\lambda^{(k)}_{t} = (1-\alpha_{lr} \cdot t^{-\phi})\lambda^{(k)}_{t-1} + \alpha_{lr} \cdot t^{-\phi}\bar{\lambda}^{(k)}$
            \EndFor
            \State $t = t + 1$
        \EndWhile
    \end{algorithmic}
\end{algorithm}

\subsection{Computational Demands} \label{S-sec:comp_demands}
A direct implementation of Algorithm \ref{alg:ESS_ext} can be computationally expensive due to multiple likelihood evaluations during the repeated angle-refinement step of the  slice-sampling component.
Naively, this would involve recomputing the linear predictor $\bm \mu_{(k)} =\alpha^{(k)}+ \bm X^{(k)} \bm \beta^{(k)}$
and the residual $\bm r_{(k)} = \bm y^{(k)} - \bm \mu_{(k)}$
for each study $k=T,1,\ldots,K$ at each likelihood evaluation. However, careful evaluations of the likelihood 
can avert unnecessary computations by storing and updating the residuals $\bm r_{(k)}$  efficiently. 
For simplicity, assume that a single Gibbs-step via ESS only updates parameters involving a subset $\mathcal J \subset \{1, \ldots, p\}$ of the regression coefficients in a single dataset $k, k\geq 1$.
Each proposed parameter update 
$\bm \beta_{\mathcal J}^{(k, t-1)} \to \bm \beta_{\mathcal J}^{(k, t)} $ only requires an update of the form 
$\bm r^{(t)}_{(k)} = \bm r^{(t-1)}_{(k)}  + \Delta \bm r$, where $\Delta \bm r = \bm X^{(k)}_{\mathcal J} (\bm \beta_{\mathcal J}^{(k,t-1)} - \bm \beta_{\mathcal J}^{(k,t)})$ for dataset $k$, which is significantly faster than computing the full product $\bm X^{(k)}\be^{(k)}$ for all datasets when $|\mathcal J|$ is small. 
In our numerical studies, larger blocks did not improve runtime meaningfully, whereas singleton blocks gave the best mixing. By default, we therefore set the size of each block to $1$.

\section{Group-TL prior}\label{S-sec:group-TL}
In many instances, predictors are naturally organized into groups. For example, categorical variables are typically encoded as a set of dummy variables, and gene-expression measurements often cluster by biological pathway. Similarly, clinical lab measurements frequently form grouped effects because they provide complementary information on a physiological system.
Standard penalized regression methods such as Lasso estimators do not perform well in such settings, and thus it is important to account for such group structures. 
 
To account for group structures in predictors, we consider an extension of our TL prior. 
In the following, each variable $j=1, \ldots, p$ 
is assumed to belong to one of $R\geq 1$ pre-defined groups $\mathcal G_r \subset \{1, \ldots, p\}, r=1, \ldots, R$ of variables of sizes $g_r = |\mathcal G_r|$.
The group Lasso penalty
$\sum_r \lambda _r \| \bm b_{\mathcal G_r} \|_2$ 
is a popular penalty function to introduce group-level regularization for $\bm b_{\mathcal G_r}=(b_j)_{j \in \mathcal{G}_r}$ into data analysis. For each group $\mathcal G_r$, the group Lasso estimator $\widehat{\bm b}_{GL}$ either sets $\hat b_j = 0$ for all $j \in \mathcal G_r$ or has $\hat b_j \neq 0$ for all $j \in \mathcal G_r$. 
A Bayesian version of the group Lasso assumes independent multivariate Laplace distributions for each group of coefficients $\pi(\bm b) \propto \exp({\sum_{r=1}^{R} -\lambda \|\bm b_{\mathcal G_r}\|_2})$,
which can be represented 
as a scale-mixture of a mean zero normal distribution 
$\bm b_{\mathcal G_r} | z_r^2 \ind N(\bm{0}_{g_r}, z_r^2 \bm{I}_{g_r})$ with $z_r^2 \iid Gam\left((g_r + 1)/2, \lambda^2/2 \right)$ such that
\begin{equation} \label{S-eq: BGL int}
   \exp\left(-\lambda \|\bm b_{\mathcal G_r}\|_2\right) \propto \int_{0}^{\infty} z_r^{-1} \exp\left(-\frac{\| \bm b_{\mathcal G_r}\|_2^2}{2z_r^2}  -\frac{z_r^2 \lambda^2}{2}\right)  dz^2_r. 
\end{equation}
Bayesian inference under the group Lasso assigns, almost surely, zero posterior probability on the event  $\bm b_{\mathcal G_r}= \bm 0_{g_r}$. To remedy this, we adopt in the following lemma an augmented variable  representation similar to \eqref{eq:gen_neuro} and \eqref{eq:bias} of a DSS distribution with a multivariate slab density that admits an approximate Bayesian group Lasso prior.  

\begin{lemma} \label{S-lemma: BGL}
Consider random vectors $\bm b_{\mathcal G_r} = (b_j; j\in \mathcal G_r)$ defined by the augmented variable representation 
with activation and slab components of the form,  
\begin{align}\label{S-rep:SSP:BGL}
b_j &= 
H_{\psi}(v_r) \times W_{\tau_r}(e_j) \text{ for } \: j \in \mathcal G_r, r=1, \ldots, R, \text{ where }  \nonumber \\
 H_{\psi}(v_r) &= \max(0, v_{r} - \psi) \text{ and } W_{\tau_r}(e_j) = \tau_r e_j, \\
e_j, v_r & \iid N(0,1) \text{ for } j=1, \ldots, p, r=1, \ldots, R.   
\end{align} 
Then, the prior distribution for $\bm b_{\mathcal G_r}$ corresponds to a grouped DSS distribution of the form
\begin{align*}
A_r &\iid Bern(\omega^{(T)}) \text{ with } \omega^{(T)} = 1-\Phi(\psi),\\
\pi(\bm{b}_{\mathcal G_r}) &= (1-A_r) \delta_{\bm{0}_{g_r}} + A_r \cdot \pi_A(\bm{b}_{\mathcal G_r}).\nonumber
\end{align*}
Moreover, the slab-distribution is given by
\begin{align}\label{S-eq:group:slab}
\pi_A( \bm b_{\mathcal G_r}) 
&= \frac{1}{ (2\pi )^{(g_r+1)/2}  \tau_r^{g_r} (1- \Phi(\psi^{(T)}))} 
\int_{0}^{\infty} u^{-g_r} \exp\left(-\frac{\|\bm{b}_{\mathcal G_r}\|_2^2}{2u^2\tau_r^2} -\frac{(u+\psi)^2}{2}\right) du \\
&= 
\frac{ 2 }{ (2\pi)^{(g_r+1)/2} ~ \tau_r^{(g_r+1)/2} } \times ||\bm b_{\mathcal G_r} || ^{ -\frac{g_r-1}{2} }_{2}  K_{\frac{g_r-1}{2}} \left( \frac{ ||\bm b_{\mathcal G_r} ||_{2}  } {\tau_r} \right) \qquad \text{ for } \psi=0, \nonumber  
\end{align}
For $g_r>1$, the density has exponential tails
\begin{align} \label{S-eq:group:tail}
\pi_{A}(\bm b_{\mathcal G_r}) \Capprox 
\begin{cases}  
 \| \bm b_{\mathcal G_r} \|_2 ^{1-g_r} & \text{ as }  \| \bm b_{\mathcal G_r} \|_2 \to 0 \\
\exp\left \{ - \frac{\| \bm b_{\mathcal G_r} \|}{ \tau_r}- \psi \sqrt{\frac{\| \bm b_{\mathcal G_r} \|_2}{ \tau_r}}  \right \} \times  \| \bm b_{\mathcal G_r} \|_2 ^{-g_r/2} 
& \text{ as }   \| \bm b_{\mathcal G_r} \|_2 \to +\infty.
\end{cases}
\end{align}
\end{lemma}
\begin{figure}[H]
    \centering
    \begin{subfigure}[b]{\linewidth}
        \centering
        \includegraphics[width=0.8\linewidth]{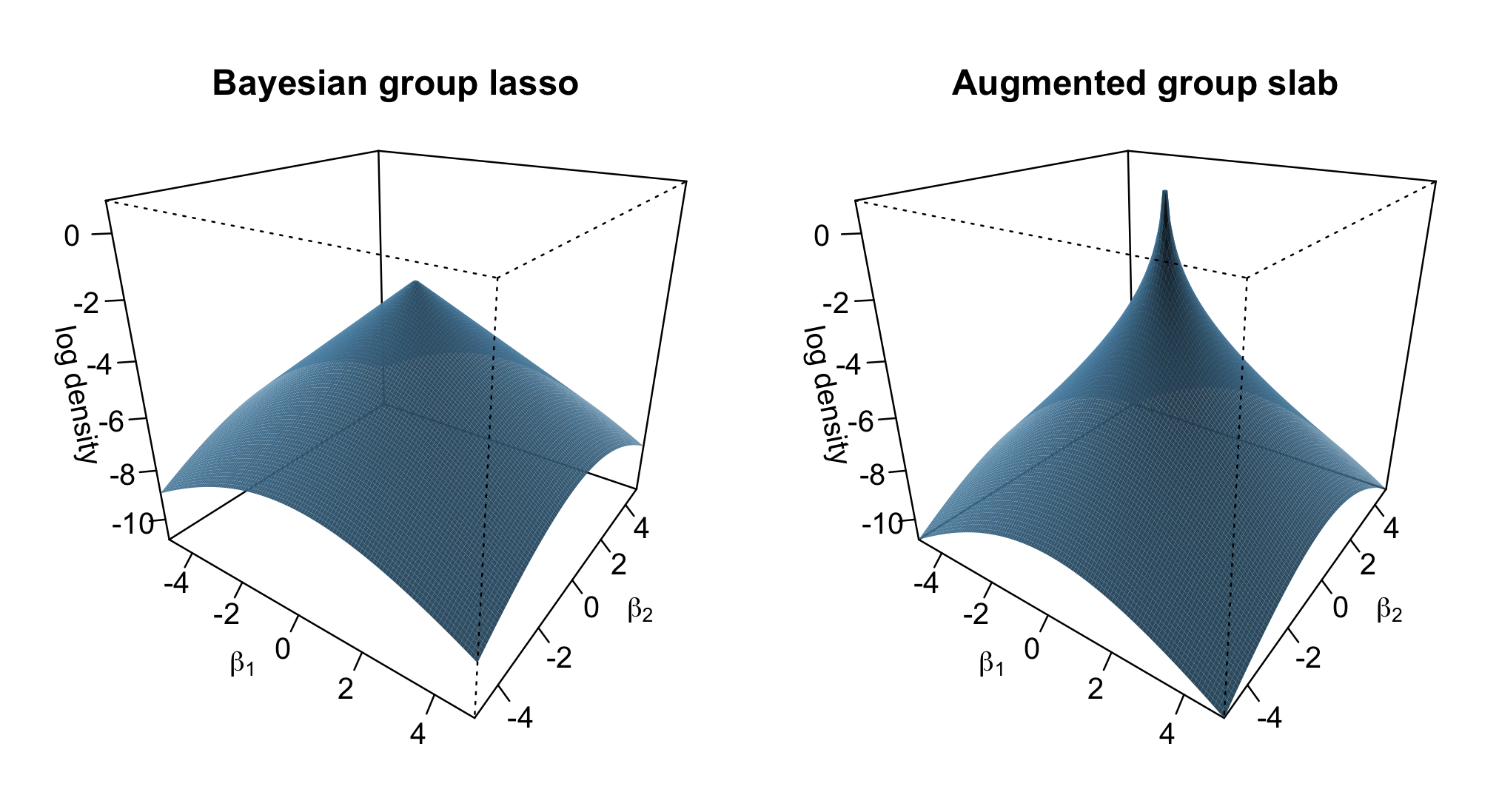}
        \caption{Log density functions of the Bayesian group Lasso and the proposed group slab.}
        \label{S-fig:group_prior_visualization}
    \end{subfigure}
    \vspace{1em}
    \begin{subfigure}[b]{\linewidth}
    \includegraphics[width=0.9\linewidth]{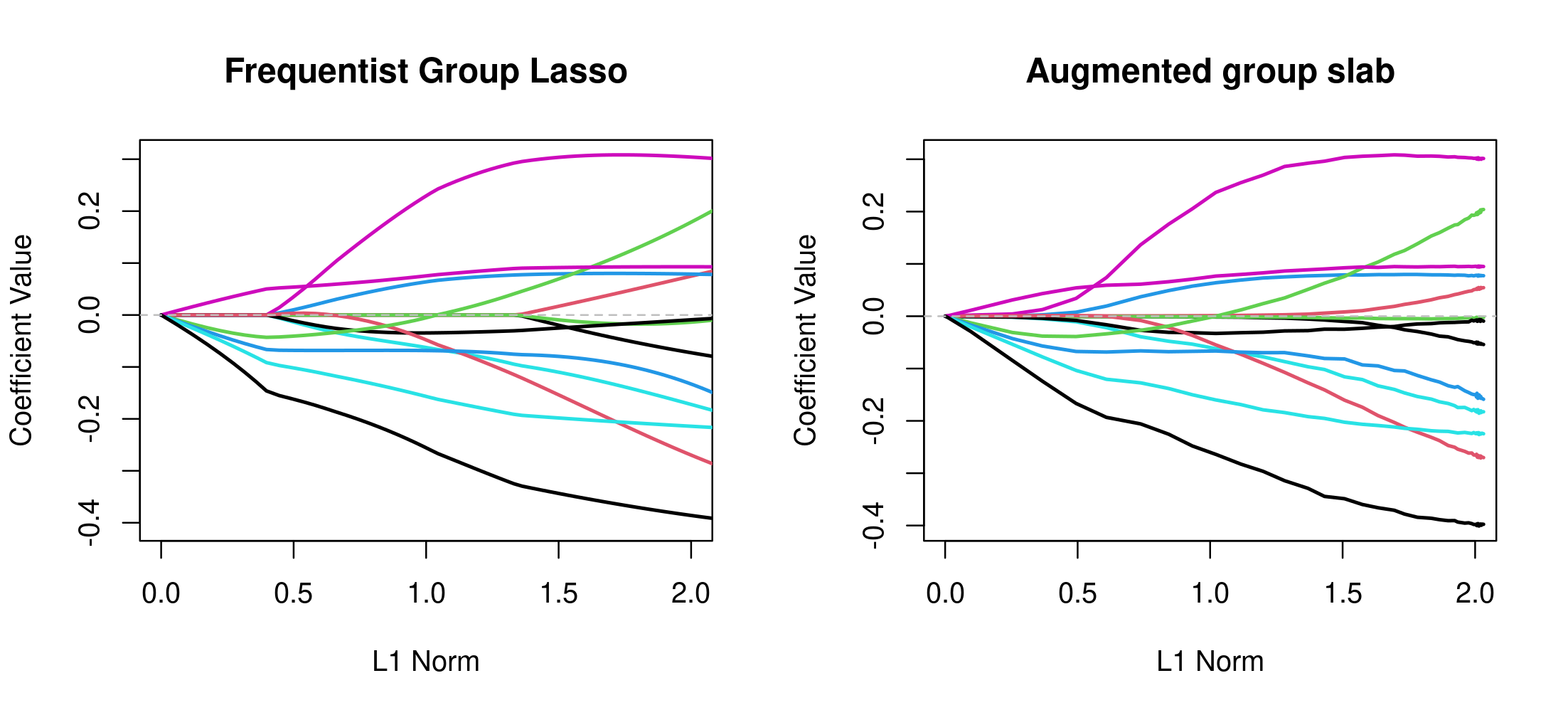}
        \caption{Solution paths of the frequentist group Lasso and the proposed group slab.}
        \label{S-fig: BGL sol path}
    \end{subfigure}
    \caption{Comparison of the augmented group slab density with the Bayesian group Lasso (Panel (a)) and the frequentist group Lasso (Panel (b)).}
\end{figure}
Figure~\ref{S-fig:group_prior_visualization} shows that the group slab distribution \eqref{S-eq:group:slab} is more spiked at zero and has slightly lighter tails than the Bayesian group lasso. Figure~\ref{S-fig: BGL sol path} compares the solution paths of the group Lasso to the proposed group slab for the analysis of the Boston housing dataset, which are nearly identical.
Lemma \ref{S-lemma: BGL} shows that the integrands that define the above group-slab prior distribution $\pi_A(\bm b_{\mathcal G_r})$ and the Bayesian group Lasso prior distribution \eqref{S-eq: BGL int} only differ by the term $z_r^{-g_r}$, and the tails of the two group-prior distributions deviate by a factor  $||\bm b_{\mathcal G_r} ||^{-g_r/2}$ when $\psi=0$. %
Crucially, the simple augmented parameterization \eqref{S-rep:SSP:BGL} preserves the group-level shrinkage property of the group Lasso, as all coefficients $b_j$ within group $j \in \mathcal G_r$ share the single scale parameter $\tau_r$. Therefore small values of $\tau_r$ simultaneously shrink the entire vector $\bm b_{\mathcal G_r}$ toward the origin. The group-DSS prior can also be used to account for grouped-covariate structures for the covariate-effect vector $\bm \beta$ in the target data.  

\section{Additional Simulation Experiments}
\label{S-app: additional sim}

This section reports additional results and comparisons to alternative data-analysis approaches, which could not be presented in the main document due to space limitations. For Sections \ref{S-app: sim t3}--\ref{S-app: sim quantile}, in addition to the metrics reported in the main document, we report the coverage and length of confidence intervals for both active ($\text{Cov}_1$, $\text{Len}_1$) and inactive coefficients ($\text{Cov}_0$, $\text{Len}_0$), as well as the interval scores for both active ($\text{Int}_1$) and inactive coefficients ($\text{Int}_0$).

\subsection{Additional Results for Section \ref{sec: internal_sim}}

\begin{figure}[H]
\centering
\includegraphics[width=\linewidth]{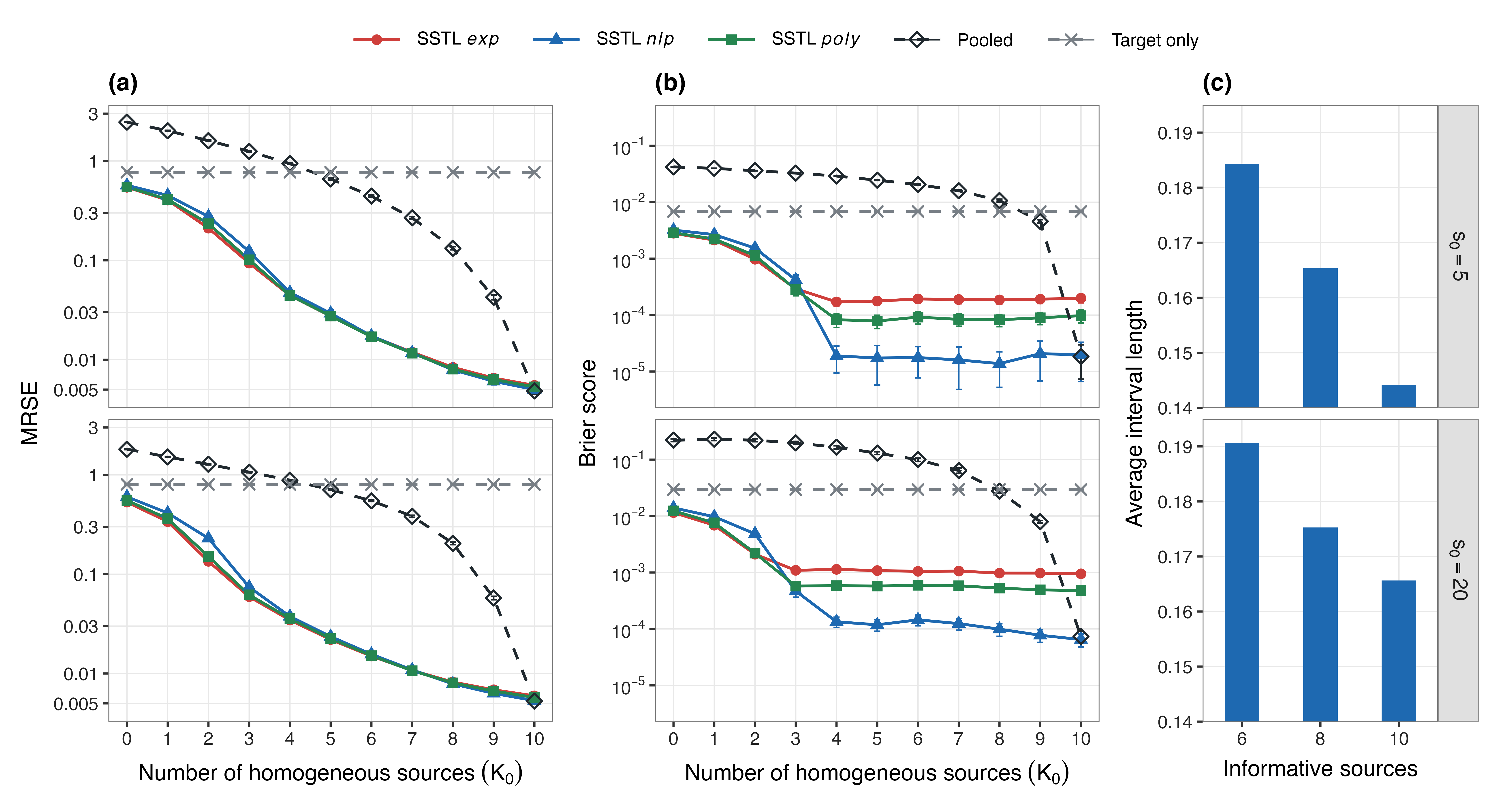}
\caption{Gaussian regression with $p=500$, $K=10$ sources and $s_0=5$ (top) or $s_0=20$ (bottom). Panels (a) and (b) show MRSE and Brier scores. Panel (c) shows the mean length of $95\%$ credible intervals for active coefficients under SSTL \textit{nlp}.}
\label{S-fig:slab_sparsity}
\end{figure}

Figure~\ref{S-fig:slab_sparsity} extends the comparison in Figure~\ref{fig: exp1_trans} from $s_0=10$ to $s_0=5$ and $s_0=20$. In both settings, the three SSTL slabs yield similar MRSE. With at least four homogeneous sources, \textit{nlp} has the lowest Brier score among the three slabs.

\clearpage

\subsection{Higher-Dimensional Scenario}

Here, we specify an additional higher-dimensional scenario similar to \citep{supp-tian2023transfer}: In summary, $p=1000$, $s_0=15$, $n_k = 100$ for $k=T,1,\dots,K,$ $K \in \{2,4,6,8,10\}$, and heterogeneity levels $h \in \{10,20\}$ (see below for the latter). Covariates in $\mathcal D^{(T)}$ are iid $N_p(\bm 0, \bm \Sigma)$, \(\Sigma_{ij}=0.9^{|i-j|}\), whereas source covariates $\bm X^{(k)}_i $ are iid  \(t_4\)-distributed. Log-survival times follow a Gaussian AFT with unit error variance, intercept $\alpha=0$,  target coefficients $\beta_{0j}=0.5$ for $j=1, \ldots, s_0$ and $\beta_{0j}=0$ otherwise. Source coefficients are set to $\beta^{(k)}_{0j} = 0.5 + (h/p)R^{(k)}_j$ for $j \in  \mathcal A^{(k)}$ and $\beta^{(k)}_{0j} =(h/p)R^{(k)}_j$ for $j \notin  \mathcal A^{(k)}$, where \(R^{(k)}_j \in \{-1,1\}\) are independent Rademacher random variables. For the first $K/2$ (`informative') source datasets, $\mathcal A^{(k)} = \{1,\dots,s_0\}$. For each of the remaining $K/2$ (`noninformative') source datasets, $\cA^{(k)}=\{s_0+1,\ldots,2s_0\} \cup \cB^{(k)}$, where \(\cB^{(k)}\) is a randomly selected subset of $\{2s_0+1,\ldots,p\}$ with size $|\cB^{(k)}|=s_0$. Furthermore, an intercept $\alpha^{(k)}=0.5$ is added to each noninformative source, while $\alpha^{(k)}=0$ for the remaining source studies.

\begin{figure}[H]
    \centering
    \includegraphics[width=0.9\linewidth]{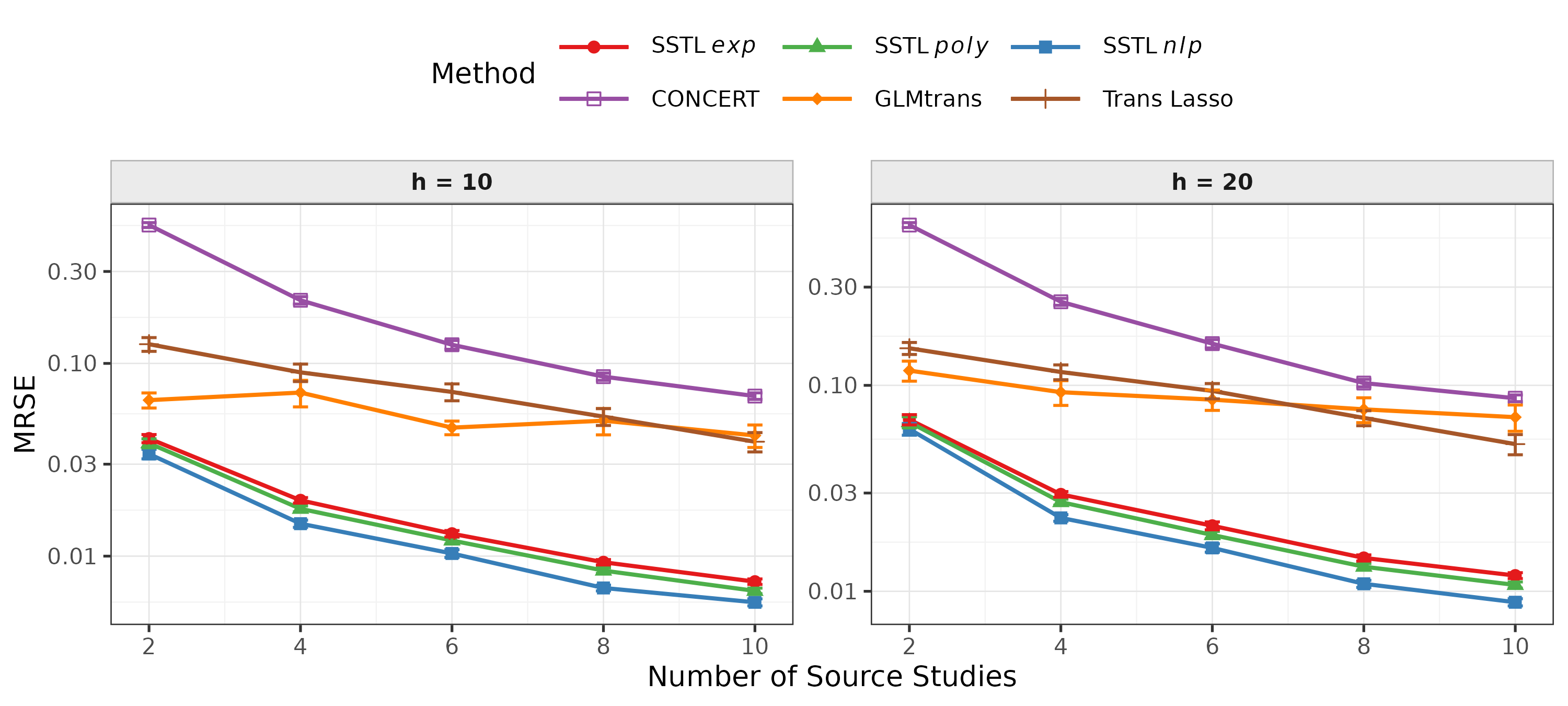}
    \caption{MRSE for higher-dimensional scenario $p=1{,}000$ and $s_0=15$, with source heterogeneity level $h\in\{10,20\}$.}
    \label{S-fig:additional_high_dim}
\end{figure}

Figure \ref{S-fig:additional_high_dim} shows a similar relative performance of SSTL compared to the alternative models as in the experiments in Section \ref{sec: sim comparison}. All three SSTL methods consistently outperform all competing methods.

\clearpage
\subsection{Robust linear regression}\label{S-app: sim t3}

We generate covariates and regression coefficients following the procedure in Section~\ref{sec: sim comparison}. The outcome data is generated from $y_i^{(k)}=\bm x_i^{(k)\prime}\bm\beta_0^{(k)}+\varepsilon_i^{(k)}$, where the errors are independently drawn from (i) a $t_3$ distribution, (ii) the normal mixture $0.9N(0,1)+0.1N(0,10)$, and (iii) a skew-$t_5$ distribution with unit scale and shape parameter 1, centered to have mean zero. We compare with Trans-PtLR \citep{supp-pan2025robust} and the elastic-net Huber transfer learning method (EN-Huber) of Yuan and Ren \citep{supp-yuan2024transfer}. Table~\ref{S-tab:sim_t3} reports the results.

\begin{table}[H]
\centering
\caption{Simulation results for robust linear regression.}
\label{S-tab:sim_t3}
\footnotesize
\setlength{\tabcolsep}{3pt}
\renewcommand{\arraystretch}{0.96}
\begin{tabular}{@{}l c r c r r r r r r r r@{}}
\toprule
Method & $K$ & MRSE & $10^2\times$ Brier & F1 & Cov$_1$ & Cov$_0$ & Len$_1$ & Len$_0$ & Int$_1$ & Int$_0$ & Int$_{\mathrm{all}}$ \\
\midrule
\multicolumn{12}{@{}l}{\textit{Panel A. $t_3$ errors}} \\
SSTL \textit{exp} & 2 & \textbf{0.372} & 0.671 & \textbf{0.747} & \textbf{0.672} & \textbf{1.000} & 0.467 & 0.009 & \textbf{3.797} & 0.009 & \textbf{0.085} \\
SSTL \textit{nlp} & 2 & 0.380 & \textbf{0.662} & 0.737 & 0.666 & \textbf{1.000} & \textbf{0.440} & \textbf{0.003} & 4.580 & \textbf{0.003} & 0.095 \\
SSTL \textit{poly} & 2 & 0.382 & 0.664 & 0.736 & 0.661 & \textbf{1.000} & 0.460 & 0.006 & 4.222 & 0.006 & 0.090 \\
Trans-PtLR & 2 & 0.558 & 8.618 & 0.287 & -- & -- & -- & -- & -- & -- & -- \\
EN-Huber & 2 & 0.698 & 1.628 & 0.529 & -- & -- & -- & -- & -- & -- & -- \\
\hdashline
\addlinespace[0.25em]
SSTL \textit{exp} & 8 & 0.037 & 0.090 & 0.983 & 0.880 & \textbf{1.000} & 0.241 & 0.003 & 0.528 & 0.004 & 0.014 \\
SSTL \textit{nlp} & 8 & \textbf{0.029} & \textbf{0.038} & \textbf{0.989} & \textbf{0.913} & \textbf{1.000} & \textbf{0.231} & \textbf{0.001} & \textbf{0.430} & \textbf{0.001} & \textbf{0.009} \\
SSTL \textit{poly} & 8 & 0.037 & 0.065 & 0.984 & 0.887 & \textbf{1.000} & 0.242 & 0.002 & 0.515 & 0.002 & 0.012 \\
Trans-PtLR & 8 & 0.336 & 15.812 & 0.332 & -- & -- & -- & -- & -- & -- & -- \\
EN-Huber & 8 & 0.512 & 1.504 & 0.686 & -- & -- & -- & -- & -- & -- & -- \\
\midrule
\multicolumn{12}{@{}l}{\textit{Panel B. Contaminated normal errors}} \\
SSTL \textit{exp} & 2 & \textbf{0.257} & 0.481 & \textbf{0.842} & \textbf{0.750} & \textbf{1.000} & 0.435 & 0.009 & \textbf{2.508} & 0.009 & \textbf{0.059} \\
SSTL \textit{nlp} & 2 & 0.273 & 0.473 & 0.822 & 0.738 & \textbf{1.000} & \textbf{0.411} & \textbf{0.003} & 3.212 & \textbf{0.003} & 0.067 \\
SSTL \textit{poly} & 2 & 0.264 & \textbf{0.460} & 0.830 & 0.748 & \textbf{1.000} & 0.432 & 0.006 & 2.660 & 0.006 & \textbf{0.059} \\
Trans-PtLR & 2 & 0.523 & 6.358 & 0.360 & -- & -- & -- & -- & -- & -- & -- \\
EN-Huber & 2 & 0.667 & 1.666 & 0.561 & -- & -- & -- & -- & -- & -- & -- \\
\hdashline
\addlinespace[0.25em]
SSTL \textit{exp} & 8 & 0.022 & 0.074 & 0.988 & 0.907 & \textbf{1.000} & 0.215 & 0.003 & 0.361 & 0.003 & 0.010 \\
SSTL \textit{nlp} & 8 & \textbf{0.017} & \textbf{0.023} & \textbf{0.995} & \textbf{0.932} & \textbf{1.000} & \textbf{0.204} & \textbf{0.001} & \textbf{0.339} & \textbf{0.001} & \textbf{0.007} \\
SSTL \textit{poly} & 8 & 0.022 & 0.051 & 0.990 & 0.912 & \textbf{1.000} & 0.212 & 0.002 & 0.385 & 0.002 & 0.009 \\
Trans-PtLR & 8 & 0.311 & 8.446 & 0.439 & -- & -- & -- & -- & -- & -- & -- \\
EN-Huber & 8 & 0.464 & 1.760 & 0.681 & -- & -- & -- & -- & -- & -- & -- \\
\midrule
\multicolumn{12}{@{}l}{\textit{Panel C. Skewed-$t_5$ errors}} \\
SSTL \textit{exp} & 2 & 0.107 & 0.235 & 0.941 & 0.877 & \textbf{1.000} & 0.363 & 0.008 & 1.103 & 0.008 & 0.030 \\
SSTL \textit{nlp} & 2 & \textbf{0.091} & \textbf{0.143} & \textbf{0.953} & \textbf{0.894} & \textbf{1.000} & \textbf{0.342} & \textbf{0.002} & \textbf{1.045} & \textbf{0.002} & \textbf{0.023} \\
SSTL \textit{poly} & 2 & 0.106 & 0.190 & 0.944 & 0.879 & \textbf{1.000} & 0.360 & 0.005 & 1.150 & 0.005 & 0.028 \\
Trans-PtLR & 2 & 0.511 & 4.632 & 0.456 & -- & -- & -- & -- & -- & -- & -- \\
EN-Huber & 2 & 0.601 & 1.966 & 0.568 & -- & -- & -- & -- & -- & -- & -- \\
\hdashline
\addlinespace[0.25em]
SSTL \textit{exp} & 8 & 0.012 & 0.054 & 0.993 & 0.934 & \textbf{1.000} & 0.179 & 0.002 & 0.249 & 0.002 & 0.007 \\
SSTL \textit{nlp} & 8 & \textbf{0.009} & \textbf{0.005} & \textbf{1.000} & \textbf{0.942} & \textbf{1.000} & \textbf{0.174} & \textbf{0.000} & \textbf{0.224} & \textbf{0.000} & \textbf{0.005} \\
SSTL \textit{poly} & 8 & 0.011 & 0.030 & 0.994 & 0.941 & \textbf{1.000} & 0.178 & 0.001 & 0.240 & 0.001 & 0.006 \\
Trans-PtLR & 8 & 0.294 & 2.652 & 0.596 & -- & -- & -- & -- & -- & -- & -- \\
EN-Huber & 8 & 0.347 & 2.316 & 0.641 & -- & -- & -- & -- & -- & -- & -- \\
\bottomrule
\end{tabular}
\end{table}

\clearpage
\subsection{Logistic regression}\label{S-app: sim logistic}

We use the sample sizes and covariate distribution of Section~\ref{sec: sim comparison} and randomly set the first 10 target coefficients to $\pm1$. We set half of the $K\in\{2,8\}$ sources to each of the homogeneous and heterogeneous settings. We specify the outcome data following $\mathrm{logit}\{P(y_i^{(k)}=1\mid\bm x_i^{(k)})\}=\mu_i^{(k)}=\bm x_i^{(k)\prime}\bm\beta_0^{(k)}$. Competing methods include GLMtrans \citep{supp-tian2023transfer}, CONCERT \citep{supp-CONCERT}, TransHDGLM \citep{supp-li2023estimation}, transreg \citep{supp-rauschenberger2023penalized}, ptLasso \citep{supp-craig2025pretraining}, and the data shared lasso \citep{supp-gross2016data} in the GLM form of Ollier and Viallon \citep{supp-ollier2017regression}. GLMtrans and TransHDGLM construct confidence intervals from their debiased estimators. Table~\ref{S-tab:sim_logistic} reports the results.

\begin{table}[H]
\centering
\caption{Simulation results for logistic regression.}
\label{S-tab:sim_logistic}
\footnotesize
\setlength{\tabcolsep}{3pt}
\renewcommand{\arraystretch}{0.93}
\begin{tabular}{@{}l c r c r r r r r r r r@{}}
\toprule
Method & $K$ & MRSE & $10^2\times$ Brier & F1 & Cov$_1$ & Cov$_0$ & Len$_1$ & Len$_0$ & Int$_1$ & Int$_0$ & Int$_{\mathrm{all}}$ \\
\midrule
SSTL \textit{exp}        & 2 & \textbf{0.545} & 1.009 & \textbf{0.614} & 0.527 & \textbf{1.000} & 0.914 & 0.026 & 12.565 & 0.026 & 0.277 \\
SSTL \textit{nlp}        & 2 & 0.588 & 1.013 & 0.586 & 0.516 & \textbf{1.000} & 0.907 & \textbf{0.010} & 14.577 & \textbf{0.010} & 0.301 \\
SSTL \textit{poly}       & 2 & 0.576 & \textbf{0.982} & 0.604 & 0.530 & \textbf{1.000} & 0.999 & 0.023 & 12.595 & 0.023 & \textbf{0.275} \\
GLMtrans                 & 2 & 0.765 & 2.642 & 0.324 & \textbf{0.596} & 0.987 & 1.298 & 1.274 & \textbf{4.446} & 1.317 & 1.380 \\
CONCERT                  & 2 & 0.650 & 1.362 & 0.533 & --    & --    & --    & --    & --    & --    & --    \\
TransHDGLM               & 2 & 0.764 & 3.646 & 0.368 & 0.079 & 0.973 & \textbf{0.475} & 0.445 & 20.347 & 0.496 & 0.893 \\
transreg                 & 2 & 0.670 & 5.540 & 0.327 & --    & --    & --    & --    & --    & --    & --    \\
ptLasso                  & 2 & 0.744 & 3.754 & 0.384 & --    & --    & --    & --    & --    & --    & --    \\
Data shared lasso        & 2 & 0.725 & 5.836 & 0.301 & --    & --    & --    & --    & --    & --    & --    \\
\hdashline
\addlinespace[0.25em]
SSTL \textit{exp}        & 8 & 0.082 & 0.177 & 0.965 & 0.857 & \textbf{1.000} & 0.655 & 0.013 & 1.747 & 0.013 & 0.048 \\
SSTL \textit{nlp}        & 8 & \textbf{0.069} & \textbf{0.099} & \textbf{0.970} & \textbf{0.896} & \textbf{1.000} & 0.638 & \textbf{0.003} & 1.673 & \textbf{0.003} & \textbf{0.036} \\
SSTL \textit{poly}       & 8 & 0.072 & 0.130 & 0.966 & 0.892 & \textbf{1.000} & 0.675 & 0.009 & \textbf{1.561} & 0.009 & 0.040 \\
GLMtrans                 & 8 & 0.642 & 2.662 & 0.336 & 0.696 & 0.987 & 1.342 & 1.320 & 3.350 & 1.367 & 1.407 \\
CONCERT                  & 8 & 0.306 & 0.618 & 0.825 & --    & --    & --    & --    & --    & --    & --    \\
TransHDGLM               & 8 & 0.499 & 2.964 & 0.523 & 0.087 & 0.975 & \textbf{0.477} & 0.439 & 14.841 & 0.483 & 0.770 \\
transreg                 & 8 & 0.589 & 10.468 & 0.251 & --    & --    & --    & --    & --    & --    & --    \\
ptLasso                  & 8 & 0.629 & 3.744 & 0.506 & --    & --    & --    & --    & --    & --    & --    \\
Data shared lasso        & 8 & 0.463 & 15.924 & 0.209 & --    & --    & --    & --    & --    & --    & --    \\
\bottomrule
\end{tabular}
\end{table}

\clearpage
\subsection{Poisson regression}\label{S-app: sim poisson}

We use the same design as in Section~\ref{S-app: sim logistic} above to construct $\mu_i^{(k)}$ and generate the outcome data from $y_i^{(k)}\sim\mathrm{Poisson}\{\exp(\mu_i^{(k)})\}$ for each $i,k$. Following Tian and Feng~\citep{supp-tian2023transfer}, we truncate each covariate at $\pm0.5$ before computing $\mu_i^{(k)}$ in the target and source studies. We compare with GLMtrans \citep{supp-tian2023transfer}, TransHDGLM \citep{supp-li2023estimation}, and the data shared lasso \citep{supp-gross2016data,supp-ollier2017regression}.Table~\ref{S-tab:sim_poisson} reports the results.

\begin{table}[H]
\centering
\caption{Simulation results for Poisson regression.}
\label{S-tab:sim_poisson}
\footnotesize
\setlength{\tabcolsep}{3pt}
\renewcommand{\arraystretch}{0.93}
\begin{tabular}{@{}l c r c r r r r r r r r@{}}
\toprule
Method & $K$ & MRSE & $10^2\times$ Brier & F1 & Cov$_1$ & Cov$_0$ & Len$_1$ & Len$_0$ & Int$_1$ & Int$_0$ & Int$_{\mathrm{all}}$ \\
\midrule
SSTL \textit{exp}        & 2 & 0.023 & 0.085 & 0.990 & 0.938 & \textbf{1.000} & 0.519 & 0.011 & 0.618 & 0.011 & 0.023 \\
SSTL \textit{nlp}        & 2 & \textbf{0.013} & \textbf{0.011} & \textbf{0.996} & \textbf{0.953} & \textbf{1.000} & \textbf{0.441} & \textbf{0.001} & \textbf{0.500} & \textbf{0.001} & \textbf{0.011} \\
SSTL \textit{poly}       & 2 & 0.020 & 0.038 & 0.995 & 0.950 & \textbf{1.000} & 0.495 & 0.005 & 0.560 & 0.005 & 0.016 \\
GLMtrans                 & 2 & 0.462 & 5.418 & 0.459 & 0.544 & 0.949 & 0.788 & 0.776 & 4.919 & 0.993 & 1.072 \\
TransHDGLM               & 2 & 0.542 & 26.506 & 0.161 & 0.386 & 0.733 & 0.543 & 0.545 & 8.603 & 2.222 & 2.350 \\
Data shared lasso        & 2 & 0.399 & 14.836 & 0.228 & --    & --    & --    & --    & --    & --    & --    \\
\hdashline
\addlinespace[0.25em]
SSTL \textit{exp}        & 8 & 0.005 & 0.030 & 0.995 & 0.949 & \textbf{1.000} & 0.256 & 0.002 & 0.324 & 0.002 & 0.009 \\
SSTL \textit{nlp} & 8 & 0.005 & \textbf{0.004} & \textbf{0.998} & \textbf{0.965} & \textbf{1.000} & \textbf{0.225} & \textbf{0.000} & 0.303 & \textbf{0.000} & \textbf{0.006} \\
SSTL \textit{poly}       & 8 & \textbf{0.004} & 0.012 & 0.997 & 0.959 & \textbf{1.000} & 0.247 & 0.001 & \textbf{0.295} & 0.001 & 0.007 \\
GLMtrans                 & 8 & 0.408 & 5.808 & 0.488 & 0.630 & 0.945 & 0.794 & 0.783 & 4.358 & 1.087 & 1.152 \\
TransHDGLM               & 8 & 0.281 & 22.984 & 0.196 & 0.558 & 0.767 & 0.539 & 0.541 & 4.710 & 1.962 & 2.017 \\
Data shared lasso        & 8 & 0.197 & 19.062 & 0.208 & --    & --    & --    & --    & --    & --    & --    \\
\bottomrule
\end{tabular}
\end{table}

\subsection{Quantile regression}\label{S-app: sim quantile}

We use the same design to generate covariates and regression coefficients in Section~\ref{S-app: sim logistic}. Outcome data are generated following $y_i^{(k)}=\mu_i^{(k)}+\varepsilon_i^{(k)}$ with $\varepsilon_i^{(k)}\iid t_3$ and consider estimands $\tau\in\{0.25,0.5,0.75\}$. We compare with the transfer learning method of Huang et al. \citep{supp-huang2022estimation}, Trans-SQR \citep{supp-zhang2025transfer}, and Trans-Lasso QR \citep{supp-jin2024transfer}. As target-only baselines we fit the $\ell_1$-penalized quantile regression of the \texttt{rqPen} package \citep{supp-sherwood2025rqpen} and the Bayesian spike-and-slab quantile regression of the \texttt{pqrBayes} package \citep{supp-fan2023pqrbayes} to the target data alone. Table~\ref{S-tab:sim_quantile_uniform} reports the results.

\begin{table}[H]
\centering
\caption{Simulation results for quantile regression.}
\label{S-tab:sim_quantile_uniform}\label{S-tab:sim_quantile_varying}
\footnotesize
\setlength{\tabcolsep}{3pt}
\renewcommand{\arraystretch}{0.93}
\begin{tabular}{@{}l c r c r r r r r r r r@{}}
\toprule
Method & $K$ & MRSE & $10^2\times$ Brier & F1 & Cov$_1$ & Cov$_0$ & Len$_1$ & Len$_0$ & Int$_1$ & Int$_0$ & Int$_{\mathrm{all}}$ \\
\midrule
\multicolumn{12}{@{}l}{\textit{Panel A: $\tau=0.25$}} \\
SSTL \textit{exp}        & 2 & \textbf{0.024} & 0.176 & 0.973 & 0.919 & \textbf{1.000} & 0.478 & 0.015 & \textbf{0.653} & 0.015 & 0.028 \\
SSTL \textit{nlp}        & 2 & 0.029 & \textbf{0.063} & \textbf{0.980} & 0.919 & \textbf{1.000} & \textbf{0.451} & \textbf{0.002} & 0.874 & \textbf{0.003} & \textbf{0.020} \\
SSTL \textit{poly}       & 2 & \textbf{0.024} & 0.103 & 0.979 & \textbf{0.930} & \textbf{1.000} & 0.470 & 0.009 & 0.699 & 0.009 & 0.022 \\
Huang et al.             & 2 & 0.373 & 4.606 & 0.401 & 0.864 & 0.958 & 1.477 & 1.575 & 2.364 & 1.747 & 1.759 \\
Trans-SQR                & 2 & 0.410 & 9.068 & 0.306 & --    & --    & --    & --    & --    & --    & --    \\
Trans-Lasso QR           & 2 & 0.547 & 10.442 & 0.267 & --    & --    & --    & --    & --    & --    & --    \\
$\ell_1$-QR (target)     & 2 & 0.709 & 14.012 & 0.217 & --    & --    & --    & --    & --    & --    & --    \\
Bayesian QR (target)     & 2 & 0.622 & 1.188 & 0.536 & 0.460 & \textbf{1.000} & 0.809 & 0.043 & 15.539 & 0.045 & 0.355 \\
\hdashline
\addlinespace[0.25em]
SSTL \textit{exp}        & 8 & \textbf{0.006} & 0.090 & 0.982 & 0.924 & \textbf{1.000} & 0.254 & 0.004 & 0.334 & 0.005 & 0.012 \\
SSTL \textit{nlp}        & 8 & \textbf{0.006} & \textbf{0.015} & \textbf{0.996} & 0.933 & \textbf{1.000} & \textbf{0.242} & \textbf{0.000} & \textbf{0.301} & \textbf{0.000} & \textbf{0.006} \\
SSTL \textit{poly}       & 8 & \textbf{0.006} & 0.051 & 0.988 & 0.928 & \textbf{1.000} & 0.251 & 0.002 & 0.320 & 0.003 & 0.009 \\
Huang et al.             & 8 & 0.123 & 4.212 & 0.442 & \textbf{0.936} & 0.961 & 1.782 & 1.633 & 2.117 & 1.795 & 1.801 \\
Trans-SQR                & 8 & 0.164 & 12.142 & 0.259 & --    & --    & --    & --    & --    & --    & --    \\
Trans-Lasso QR           & 8 & 0.327 & 16.421 & 0.203 & --    & --    & --    & --    & --    & --    & --    \\
$\ell_1$-QR (target)     & 8 & 0.718 & 12.928 & 0.212 & --    & --    & --    & --    & --    & --    & --    \\
Bayesian QR (target)     & 8 & 0.626 & 1.202 & 0.540 & 0.466 & \textbf{1.000} & 0.797 & 0.042 & 15.640 & 0.043 & 0.355 \\
\midrule
\multicolumn{12}{@{}l}{\textit{Panel B: $\tau=0.5$}} \\
SSTL \textit{exp}        & 2 & 0.014 & 0.080 & 0.990 & 0.933 & \textbf{1.000} & 0.431 & 0.008 & 0.540 & 0.008 & 0.018 \\
SSTL \textit{nlp}        & 2 & \textbf{0.011} & \textbf{0.007} & \textbf{0.999} & \textbf{0.946} & \textbf{1.000} & \textbf{0.403} & \textbf{0.001} & \textbf{0.496} & \textbf{0.001} & \textbf{0.011} \\
SSTL \textit{poly}       & 2 & 0.013 & 0.038 & 0.994 & 0.942 & \textbf{1.000} & 0.423 & 0.004 & 0.522 & 0.004 & 0.014 \\
Huang et al.             & 2 & 0.260 & 4.942 & 0.426 & 0.829 & 0.952 & 1.164 & 1.114 & 2.236 & 1.266 & 1.285 \\
Trans-SQR                & 2 & 0.274 & 11.334 & 0.270 & --    & --    & --    & --    & --    & --    & --    \\
Trans-Lasso QR           & 2 & 0.401 & 12.034 & 0.257 & --    & --    & --    & --    & --    & --    & --    \\
$\ell_1$-QR (target)     & 2 & 0.669 & 24.882 & 0.172 & --    & --    & --    & --    & --    & --    & --    \\
Bayesian QR (target)     & 2 & 0.609 & 1.098 & 0.550 & 0.468 & \textbf{1.000} & 0.802 & 0.023 & 15.641 & 0.023 & 0.335 \\
\hdashline
\addlinespace[0.25em]
SSTL \textit{exp}        & 8 & \textbf{0.004} & 0.047 & 0.994 & 0.930 & \textbf{1.000} & 0.227 & 0.002 & 0.288 & 0.003 & 0.009 \\
SSTL \textit{nlp}        & 8 & 0.005 & \textbf{0.009} & \textbf{0.998} & 0.934 & \textbf{1.000} & \textbf{0.218} & \textbf{0.000} & 0.316 & \textbf{0.000} & \textbf{0.006} \\
SSTL \textit{poly}       & 8 & \textbf{0.004} & 0.025 & 0.994 & 0.933 & \textbf{1.000} & 0.224 & 0.001 & \textbf{0.284} & 0.001 & 0.007 \\
Huang et al.             & 8 & 0.067 & 4.352 & 0.459 & \textbf{0.948} & 0.958 & 1.294 & 1.301 & 1.514 & 1.464 & 1.465 \\
Trans-SQR                & 8 & 0.080 & 12.322 & 0.263 & --    & --    & --    & --    & --    & --    & --    \\
Trans-Lasso QR           & 8 & 0.215 & 15.692 & 0.213 & --    & --    & --    & --    & --    & --    & --    \\
$\ell_1$-QR (target)     & 8 & 0.670 & 23.646 & 0.186 & --    & --    & --    & --    & --    & --    & --    \\
Bayesian QR (target)     & 8 & 0.607 & 1.101 & 0.549 & 0.461 & \textbf{1.000} & 0.802 & 0.023 & 15.648 & 0.023 & 0.335 \\
\midrule
\multicolumn{12}{@{}l}{\textit{Panel C: $\tau=0.75$}} \\
SSTL \textit{exp}        & 2 & 0.024 & 0.193 & 0.969 & \textbf{0.916} & \textbf{1.000} & 0.475 & 0.016 & 0.642 & 0.016 & 0.028 \\
SSTL \textit{nlp}        & 2 & 0.022 & \textbf{0.043} & \textbf{0.988} & 0.913 & \textbf{1.000} & \textbf{0.443} & \textbf{0.002} & 0.738 & \textbf{0.002} & \textbf{0.017} \\
SSTL \textit{poly}       & 2 & \textbf{0.021} & 0.103 & 0.977 & 0.915 & \textbf{1.000} & 0.467 & 0.009 & \textbf{0.627} & 0.009 & 0.021 \\
Huang et al.             & 2 & 0.392 & 4.678 & 0.384 & 0.883 & 0.958 & 1.556 & 1.626 & 2.255 & 1.812 & 1.821 \\
Trans-SQR                & 2 & 0.403 & 8.848 & 0.303 & --    & --    & --    & --    & --    & --    & --    \\
Trans-Lasso QR           & 2 & 0.522 & 10.524 & 0.260 & --    & --    & --    & --    & --    & --    & --    \\
$\ell_1$-QR (target)     & 2 & 0.699 & 14.662 & 0.208 & --    & --    & --    & --    & --    & --    & --    \\
Bayesian QR (target)     & 2 & 0.636 & 1.213 & 0.538 & 0.439 & \textbf{1.000} & 0.775 & 0.040 & 16.166 & 0.040 & 0.363 \\
\hdashline
\addlinespace[0.25em]
SSTL \textit{exp}        & 8 & 0.007 & 0.098 & 0.979 & 0.913 & \textbf{1.000} & 0.251 & 0.005 & 0.358 & 0.005 & 0.012 \\
SSTL \textit{nlp}        & 8 & 0.008 & \textbf{0.019} & \textbf{0.995} & 0.904 & \textbf{1.000} & \textbf{0.245} & \textbf{0.000} & 0.376 & \textbf{0.001} & \textbf{0.008} \\
SSTL \textit{poly}       & 8 & \textbf{0.006} & 0.058 & 0.987 & 0.922 & \textbf{1.000} & 0.249 & 0.002 & \textbf{0.34} & 0.003 & 0.010 \\
Huang et al.             & 8 & 0.129 & 4.336 & 0.434 & \textbf{0.938} & 0.959 & 1.877 & 1.657 & 2.203 & 1.818 & 1.826 \\
Trans-SQR                & 8 & 0.184 & 11.830 & 0.270 & --    & --    & --    & --    & --    & --    & --    \\
Trans-Lasso QR           & 8 & 0.313 & 15.840 & 0.211 & --    & --    & --    & --    & --    & --    & --    \\
$\ell_1$-QR (target)     & 8 & 0.696 & 15.692 & 0.189 & --    & --    & --    & --    & --    & --    & --    \\
Bayesian QR (target)     & 8 & 0.627 & 1.182 & 0.550 & 0.453 & \textbf{1.000} & 0.799 & 0.039 & 15.672 & 0.040 & 0.352 \\
\bottomrule
\end{tabular}
\end{table}

\clearpage
\section{Supporting lemma}
\begin{lemma}\label{S-Lemma-Lap:DSS}
Consider the ReLU activation function in combination with a linear slab function  \eqref{eq:linear:DSS} in the augmented representation for the covariate effects \eqref{eq:gen_neuro}.\\
(i) the DSS prior distribution $\pi(\beta)$ is then given by the hierarchical model,
\begin{align*}
A_j &\iid Bern(\omega_0) \text{ with } \omega_0 = 1-\Phi(\psi), \\
\beta_j | A_j 
&\ind  (1-A_j) \times \delta_0 + A_j \times \pi_{A}(\beta_j) 
\text{ where, when $\psi=0$,} \\
\pi_{A}(\beta_j) &= \frac{1}{ \pi \tau } K_0\left( \frac{|\beta_j|}{ \tau}  \right).
\end{align*}
(ii) Let \(\gamma\approx 0.5772156\) indicate  Euler's constant \citep{supp-abramowitz2006handbook}, as \(|\beta_j|\to 0\), 
\[
\pi_A(\beta) = \frac{1}{\pi\tau} \left[
-\log\left(\frac{|\beta|}{2\tau}\right)-\gamma
+
O\left\{
\frac{\beta^2}{\tau^2}
\left|\log\left(\frac{|\beta|}{\tau}\right)\right|
\right\}
\right].
\]
(iii) As \(|\beta|\to\infty\),
\[
\pi_A(\beta) =
\frac{\exp(-|\beta|/\tau)}
{\sqrt{2\pi\tau|\beta|}}
\left[
1-\frac{\tau}{8|\beta|}
+
O\left(\frac{\tau^2}{\beta^2}\right)
\right].
\]
\end{lemma}

\end{document}